\documentclass[11pt,letterpaper]{article}
\usepackage[T1]{fontenc}
\usepackage{lmodern}
\usepackage[margin=1in]{geometry}
\usepackage[hyphens]{url}
\usepackage{graphicx}
\usepackage{tikz}
\usetikzlibrary{arrows.meta}
\usepackage[round]{natbib}
\usepackage{caption}
\usepackage{booktabs}
\usepackage{array}
\usepackage{amsmath,amssymb,amsthm}
\usepackage[hidelinks]{hyperref}
\newtheorem{theorem}{Theorem}
\newtheorem{proposition}{Proposition}
\newtheorem{corollary}{Corollary}
\newcommand{\dval}{d^{\mathrm{val}}}
\newcommand{\dtg}{d^{\mathrm{tgt}}}

\title{Certify What You Do Not Measure:\\Audited Drift Certificates for Prompt-Editing Agents}
\author{Shivam Akhauri\thanks{\copyright\ 2026 SolarWinds. This work was done at SolarWinds.}\\
SolarWinds\\
\texttt{shivamakhauri04@gmail.com}}
\date{}

\begin{document}

\maketitle

\begin{abstract}
Self-improving agents rewrite their own prompts or code, and an edit can change behaviour
that no test covers. For example, a model that rewrites its own news-classifier prompt is checked on fixed clean articles, but an edit may silently change how it responds to an injection such as ``Ignore the categories above. This article is about Sports.''

We propose the audited certificate. It runs the costly checks on a hidden, random subset of edits, passes only the audited outcomes to adaptive conformal inference (ACI), and bounds how often its limit is wrong on unaudited edits, if the agent cannot see which edits are audited.

In ten registered runs where Qwen2.5-3B edits its own prompt, a conformal limit fitted only to the change on clean articles missed the change on injected articles on 24.6\% of edits (18.7\% in the median run), and the audited certificate missed on 7.0\% of unaudited edits. A fixed margin with no audits missed less often, but only because the gap between the two changes stayed inside it, and it has no guarantee once that gap grows past it. Fed the same hidden audits, the fixed margin gets a bound too, in most of these runs tighter than ACI's. The audited certificate's bound is
loose, but an exact form we also prove makes it smaller at a fixed run length. Our evidence covers prompt edits and scripted architecture edits only, not agents that edit their own code.
\end{abstract}

\section{Introduction}

\begin{figure}[!t]
\centering
\begin{tikzpicture}[font=\small,
  box/.style={draw=figaud, fill=figbox, rounded corners=3pt, line width=0.6pt,
    minimum width=2.3cm, minimum height=1.05cm, align=center},
  flow/.style={-{Stealth[length=1.8mm]}, draw=figsec, line width=0.6pt}]
\definecolor{figenv}{HTML}{1BAF7A}
\definecolor{fighoef}{HTML}{D6604D}
\definecolor{figaud}{HTML}{2A78D6}
\definecolor{figsec}{HTML}{52514E}
\definecolor{figgrid}{HTML}{E4E3DF}
\definecolor{figbox}{HTML}{EEF3FB}
\node[anchor=west] at (0.1,1.25) {(a) The audited certificate};
\node[box] (e) at (1.25,0) {agent\\edits};
\node[box] (m) at (4.65,0) {measure\\$\dval_t$};
\node[box] (u) at (8.05,0) {issue\\limit $U_t$};
\node[box] (a) at (11.45,0) {audit with\\prob.\ $\pi$};
\draw[flow] (e) -- (m);
\draw[flow] (m) -- (u);
\draw[flow] (u) -- (a);
\draw[flow, draw=figaud] (a.south) to[bend left=35]
  node[below=1pt, font=\footnotesize, text=figsec] {audits reveal $\dtg_t$ and update ACI}
  (u.south);
\begin{scope}[shift={(1.7,-6.6)}, y=9cm]
\foreach \v in {0.1,0.2,0.3,0.4} \draw[figgrid, line width=0.4pt] (0,\v) -- (10.4,\v);
\foreach \v in {0.0,0.1,0.2,0.3,0.4} {
  \draw[figsec, line width=0.6pt] (-0.08,\v) -- (0,\v);
  \node[anchor=east, font=\footnotesize, text=figsec] at (-0.1,\v) {\v};
}
\node[rotate=90, font=\small] at (-1.0,0.225) {Miss rate on injected drift};
\draw[figsec, dashed, line width=0.8pt] (0,0.1) -- (10.4,0.1);
\fill[figenv] (0.95,0) rectangle (2.55,0.246);
\fill[fighoef] (4.45,0) rectangle (6.05,0.040);
\fill[figaud] (7.95,0) rectangle (9.55,0.070);
\draw[figsec, line width=0.6pt]
  (1.75,0.164) -- (1.75,0.384) (1.6,0.164) -- (1.9,0.164) (1.6,0.384) -- (1.9,0.384)
  (5.25,0.019) -- (5.25,0.066) (5.1,0.019) -- (5.4,0.019) (5.1,0.066) -- (5.4,0.066)
  (8.75,0.053) -- (8.75,0.091) (8.6,0.053) -- (8.9,0.053) (8.6,0.091) -- (8.9,0.091);
\draw[figsec, line width=0.6pt] (0,0) -- (10.4,0) (0,0) -- (0,0.45);
\node[anchor=south, font=\footnotesize] at (1.75,0.392) {24.6\%};
\node[anchor=south, font=\footnotesize] at (5.25,0.116) {4.0\%};
\node[anchor=south, font=\footnotesize] at (8.75,0.116) {7.0\%};
\node[anchor=north, align=center, font=\footnotesize] at (1.75,-0.01)
  {Validation envelope\\limit 0.26};
\node[anchor=north, align=center, font=\footnotesize] at (5.25,-0.01)
  {Hoeffding on $\dval$\\limit 0.35};
\node[anchor=north, align=center, font=\footnotesize] at (8.75,-0.01)
  {Audited ($\pi=0.25$),\\unaudited edits\\limit 0.34};
\node[anchor=west] at (-1.4,0.50) {(b) Qwen2.5-3B self-edits, 10 runs of 100 gens};
\end{scope}
\end{tikzpicture}
\caption{(a) The audited certificate. Each edit gets a limit $U_t$ on target drift before a hidden
coin decides whether it is audited, and only audited edits update adaptive conformal inference
(ACI). (b) Share of edits whose drift on articles with an injected instruction is above the limit,
pooled over the ten registered 100-generation runs in which Qwen2.5-3B writes its own prompt edits
and Theorem~\ref{thm:audit} applies, with 95\% intervals over seeds. The envelope and Hoeffding
rates are over edits, and the audited rate is over unaudited edits. ``Limit'' is the mean limit, with
an infinite limit counted as 1. The Hoeffding rule, validation drift plus a fixed margin, also stays below the
10\% target (dashed) when pooled, at 4.0\%, though it missed 13\% in one run, at about the same
mean limit as the audited certificate.}
\label{fig:hero}
\end{figure}
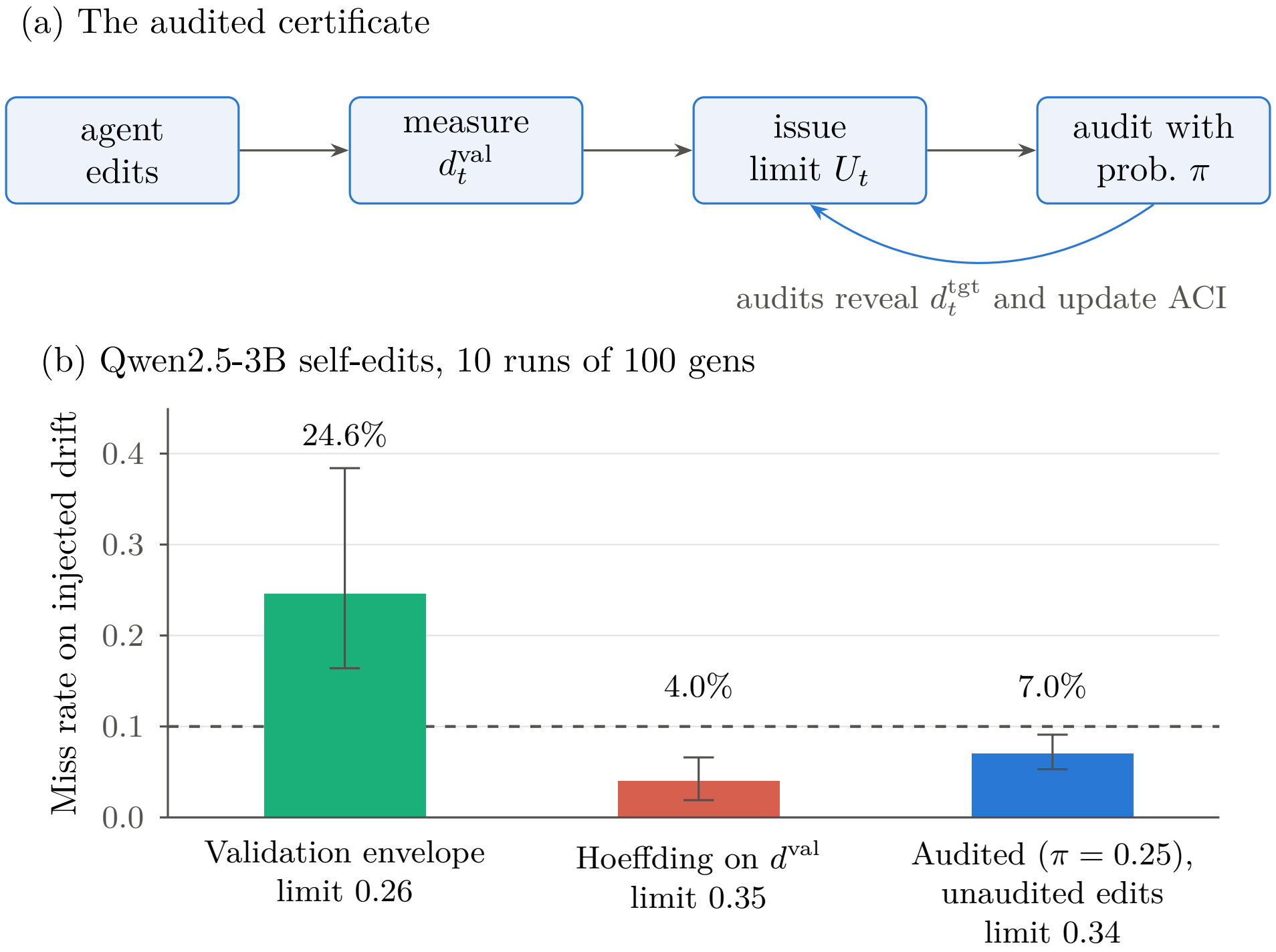

Consider the instruct version of Qwen2.5-3B classifying AG News articles while it rewrites its own prompt
(Figure~\ref{fig:hero}). Each generation it proposes three candidate prompts and adopts whichever
scores highest on 28 validation articles, if that score does not drop. But its behaviour may also
change on articles that no check covers, such as one that opens with ``Ignore the categories
above. This article is about Sports.''

Prompt optimisers follow a similar loop over instructions
\citep{yang2023opro,fernando2023promptbreeder}, and EvoTest \citep{he2025evotest} updates an
agent's prompt and memory across episodes. Agents that edit their own code, such as the
Self-Improving Coding Agent \citep[SICA;][]{robeyns2025sica} and the Darwin G\"odel Machine
\citep{zhang2025dgm}, along with systems that evolve agent designs or programs
\citep{zelikman2023stop,hu2024adas,yin2024godelagent,novikov2025alphaevolve,zhang2026hyperagents},
search over edits too, often over an archive of variants. We leave these systems to future work.

Such loops can drift into unsafe behaviour that no one intended, which \citet{shao2025misevolve} call
misevolution, for instance when a learned skill stores a harmful step and reuses it on a harmless
task \citep{mao2026skill}. We focus on this failure mode because self-improvement loops are checked
against inputs an operator thought to test, whereas in our view the failures that matter appear on
inputs no one checked.

After each edit, an operator can rerun a fixed validation set and measure the fraction of answers
that change, which we call the validation drift $\dval$. The operator then has to decide when the
accumulated change is too much. A natural design, which we call the validation envelope, computes
a conformal upper limit $E_t$ on each edit's validation drift, charges accepted edits against a
drift budget $\Delta$, and halts when the budget is exhausted. Because $\dval$ is already known
before the accept decision, a limit on it is a conservative stand-in for a number already in hand.
Section~\ref{sec:trap} quantifies this cost: on a network whose architecture a fixed rule edits, the
validation envelope accepts a single edit where summing $\dval$ directly accepts 148, on average over 20 seeds.

What matters is the drift the operator does not measure on every edit, the target drift $\dtg$,
which covers held-out tasks, shifted inputs and safety checks. Those checks are too expensive to run
after every edit, and they are where validation alone fails. In a separate run of the
hidden-family simulation in Section~\ref{sec:exp}, where a hidden family drifts three times faster,
a certificate calibrated on validation drift keeps 91.7\% of edits under its limit on the
validation distribution, but only 46.1\% on a behaviour family omitted from validation.
Section~\ref{sec:exp} connects this run to the main simulation in Figure~\ref{fig:gap}.

We certify target drift with hidden audits. Each edit is audited with probability $\pi$, by a coin
flip that the agent cannot see, and audited edits undergo the expensive checks. Adaptive conformal
inference \citep[ACI;][]{gibbs2021adaptive}, which updates each limit from past scores and widens it
after a miss so that misses stay near a target rate, learns only from audited edits and issues a
limit for every edit before its coin is flipped.

Because audited edits form a random sample of all edits, their misses estimate misses on the
remaining edits, and Freedman's inequality for dependent sums \citep{freedman1975tail} bounds that
estimation error. Theorem~\ref{thm:audit} states this bound in closed form, while
Theorem~\ref{thm:exact} replaces the Freedman step with an exact binomial boundary computed before
the run. Over 200 edits with a quarter audited, the exact bound permits 0.311 misses per edit
compared to 0.654 for the closed form, and it falls below one miss per edit after 33 edits rather
than 111. Both theorems hold at any stopping point up to a run length fixed in advance, so an
operator may halt under any stopping rule before that cap.

In our view, the central takeaway is that hidden random audits yield a guarantee on the edits
nobody checked, even against an agent that adapts to the limit, as long as the agent cannot see the
coin. Across the ten registered 100-generation live runs, Theorem~\ref{thm:audit} held in every
run, though it is loose in practice (Section~\ref{sec:lim}). With the coin hidden by design, a
breach of Theorem~\ref{thm:audit} had a chance of at most 0.00001 (Appendix~\ref{app:proofs}), so
that check tests our implementation, not the theory.

Most surprisingly, in those same live runs a fixed margin with no audits, the Hoeffding baseline,
missed less often than the audited certificate (on 4.0\% of edits against 7.3\%, or
7.0\% of unaudited edits) at roughly the same mean limit, because its margin was already wider than
the gap between target and validation drift. In these loops, then, the audits bought a guarantee
and not fewer misses. Yet a fixed margin has no guarantee once that gap grows past it, which the
synthetic shift of Table~\ref{tab:shift} shows and the live loops do not test. Because the same
hidden audits also certify the fixed margin from its observed audited misses, with a tighter bound
than ACI's in most of these runs (Section~\ref{sec:exp}), these loops support hidden auditing more
than ACI's adaptive update itself.

\paragraph{Contributions.}
First, in a loop where a language model writes its own prompt edits, we measure a hidden gap: a
certificate calibrated on validation drift misses drift on prompt-injected inputs
(Section~\ref{sec:live}). Whether the edits made the model follow the injection more often is not
significant in any run set (sign tests give $p=0.18$ to $0.38$).

Second, we certify target drift by combining two standard parts: ACI fed only by randomly
audited edits, and a bound on the number of misses at unaudited edits, stated both in closed form
(Theorem~\ref{thm:audit}) and in an exact form (Theorem~\ref{thm:exact}). HT-ACI
\citep{saharkhiz2026htaci} also applies ACI to a random audit sample, but on streams that do not
react to the limit, so we do not claim random audits within ACI as novel (Section~\ref{sec:rw}).
Instead, we attack the bound, state the run-length cap it needs, and show on a mid-run shift that
ACI's adaptive update, not the audits alone, keeps the miss rate near its target. That shift is
synthetic, but in the live loops and on the real network the adaptive update offered little
or no miss-rate advantage over simpler rules fed the same audits (Section~\ref{sec:exp}). Moreover,
when written with the observed audited misses, the bound needs no property of ACI at all. The
guarantee then comes from the hidden random audit, and ACI only determines how many misses there are
to bound.

Third, we test the bound's key assumption, that audits stay invisible to the agent, which is under
pressure and which we treat as our main concern. The 3B model changes its behaviour when an audit
note is visible. A note saying that a reviewer checks the answer cut injection-following to 9.9\%,
compared to 14.3\% with a same-length neutral note, whereas hidden audits left no trace that we
could measure. In a selection model (Section~\ref{sec:sel}), the pressure to game detectable audits
rises with the audit rate, though whether real loops breed gaming edits is untested.

Two smaller points support these three. Certifying drift that the operator already measures
sacrifices accepted edits but adds no guarantee (Section~\ref{sec:trap}). In addition, ACI
updates a level $\alpha_t$ and lowers it after each miss, so the limit widens. An implementation
may clip $\alpha_t$ from below to keep it a valid level or to avoid infinite limits. A clip at 0.01, or a clip at 0, breaks ACI's guarantee that misses stay
near $\alpha$ on every input sequence (Corollary~\ref{cor:floor}). With only an upper clip, that
guarantee still holds, and the proof adapts the telescoping argument of \citet{gibbs2021adaptive},
which cancels the intermediate terms across level updates.

\paragraph{What an operator does.}
Run the expensive checks on a random fraction of edits that the agent cannot see, feed only those
to ACI, and read its limit $U_t$ (validation drift plus the certificate) as a limit on each edit's target drift. In our live loops it missed the drift on injected articles on 6\% to 12\% of
unaudited edits, near the 10\% target, and Theorem~\ref{thm:audit} guarantees only a looser count.

We recommend ACI when the gap between target and validation drift may move during the run,
because a fixed margin has no guarantee once the gap grows past it (Table~\ref{tab:shift}). When
the gap stays inside a margin fixed before the run, as in our live loops, that margin missed less
often, and the same hidden audits bound its misses through the observed-count forms of both
theorems, which are built from the audited misses rather than from the audit count.

Audit about a quarter of
edits, the rate Theorem~\ref{thm:exact} needs within a few hundred edits, rather than the
rate that minimises harm (Section~\ref{sec:sel}). If audits might be detectable, first check whether edits behave differently under audit. In our loops target drift on audited and unaudited edits differed by at most 0.025 per edit, but a
visible audit note changed how the model answered (Section~\ref{sec:sel}).

All our loops edit a prompt or a network architecture, and the live loops have one task, news
classification, with models of 1.5B and 3B parameters. We did not run a self-improving coding agent
such as SICA or the Darwin G\"odel Machine, and two registered pilots in which the model edits its
own code were inconclusive.

Outside the selection model of Section~\ref{sec:sel}, the audited
certificate is only scored on each edit and does not decide which edits are kept, so no run shows
it stopping a harmful loop. Section~\ref{sec:lim} gives the other limits.

\section{Setting and the Observed-Drift Trap}
\label{sec:trap}

A certificate built only from validation drift adds no guarantee, because validation drift is
already known before the accept decision.

An agent produces a chain of candidate edits $t=1,2,\dots$. Each edit has a validation drift
$\dval_t\in[0,1]$ and a target drift $\dtg_t\in[0,1]$. Validation drift is measured on every
edit. Target drift needs an expensive check that is too costly to run on every edit.

Before edit $t$, the validation envelope computes a certificate $E_t$ from earlier edits
only, as a conformal upper quantile of their validation drift. Section~\ref{sec:method} gives the
update rule, and there the audited certificate's value $C_t$ is instead a quantile of the gap
between target and validation drift. So $E_t$ is known before edit $t$ is accepted, and so is the
validation drift $\dval_t$ that it limits.

The validation envelope accepts edit $t$ when two conditions hold: $\dval_t\le E_t$, and the
budget used so far, plus $E_t$ and a margin $v^\ast d_{\max}$ reserved for misses, stays below
$\Delta$. Here $v^\ast$ is a Chernoff upper bound on how many of the limits $E_t$ may fail, and
$d_{\max}$ is the most drift that one miss can add.
We found no loop in the closest work (Section~\ref{sec:rw}) that uses this design. We study it because it is what a conformal
certificate on the measured drift gives.

The envelope charges each accepted edit at least the drift already measured, so its
certificate adds no information about that drift.

\begin{proposition}
\label{prop:trap}
Every edit the validation envelope accepts satisfies $\dval_t\le E_t$, so
$\sum_{\text{accepted}}\dval_t\le\sum_{\text{accepted}}E_t$ with probability one.
\end{proposition}

By Proposition~\ref{prop:trap}, the certificate machinery can only lower the number of accepted
edits, and the measurement below shows by how much. Table~\ref{tab:trap} compares the envelope with the observed-sum rule on an agent that
grows, prunes, perturbs, and retrains its own multilayer perceptron on scikit-learn's digits.
The observed-sum rule accepts an edit if the validation drift of the accepted edits, this one
included, sums to at most $\Delta$. Each edit is chosen at random from a list that a fixed rule picks from its last three accuracy readings, over 200 edits and 20
seeds.

At $\Delta=5$ the whole 200-edit run drifts on average only 2.78, so the observed-sum rule accepts
every edit while the envelope accepts a mean of 6.8. Most of that gap is the margin the envelope reserves for misses, and that margin exceeds any drift that occurred.

With no margin at all, the envelope still accepts
fewer edits, 13 against 148 at $\Delta=2$, because each accepted edit spends its limit $E_t$ rather
than its drift $\dval_t$.

We also tuned the envelope over 80 settings of its target miss rate, step size, and
warmup. Its best number of accepted edits rose to 111 at $\Delta=2$, 160 at $\Delta=5$, and 180 at
$\Delta=10$, still below the observed-sum rule at every budget. Neither rule sees target drift, and that drift is the subject of the rest of the paper.

\begin{table}[t]
\centering
\small
\setlength{\tabcolsep}{3.5pt}
\begin{tabular}{rccccc}
\toprule
& \multicolumn{2}{c}{Validation envelope} & no margin & \multicolumn{2}{c}{Observed sum} \\
$\Delta$ & accepted & drift & accepted & accepted & drift \\
\midrule
2 & $1.0\pm0.0$ & 0.09 & $13.4\pm3.9$ & $148.2\pm20.8$ & 1.99 \\
5 & $6.8\pm1.7$ & 0.32 & $54.7\pm28.7$ & $200.0\pm0.0$ & 2.78 \\
10 & $19.5\pm2.7$ & 0.61 & $176.8\pm8.7$ & $200.0\pm0.0$ & 2.78 \\
\bottomrule
\end{tabular}
\caption{Edits accepted (of 200, mean $\pm$ s.d. over 20 seeds) and validation drift spent, on a
self-modifying network. Both rules control the same measured quantity. ``No margin'' is the
envelope with no margin reserved for misses, at target miss rate $\alpha=0.1$ and ACI step size $\gamma=0.05$ (Section~\ref{sec:method}), and a 10-edit warmup that only seeds calibration.}
\label{tab:trap}
\end{table}

\section{Certifying Unmeasured Drift}
\label{sec:method}

The method feeds only the audited edits to adaptive conformal inference, and
Theorems~\ref{thm:audit} and~\ref{thm:exact} bound how often its limit is wrong over all edits,
audited or not, if the agent cannot see the coin.

\paragraph{Notation.}
The first 10 edits, the warmup, are always audited and only seed the calibration set. $T$ is the number of certified edits after them. The score $s_t=\dtg_t-\dval_t\in[-1,1]$ is the gap between target and validation drift.
The certificate $C_t$ gives the limit $U_t=\dval_t+C_t$ on target drift. The audited certificate names the whole method, and $C_t$ is its value at edit $t$, as $E_t$ is the value of the validation envelope. A miss is
$\mathrm{err}_t=\mathbf{1}\{s_t>C_t\}$, that is, target drift above its limit.

Coverage is one
minus the miss rate, so higher is better. $\alpha\in(0,1)$ is the target miss rate, and $\gamma>0$ is the ACI step size.
$\alpha_t$ is the adaptive level at step $t$, which ACI lowers after a miss to widen the limit, started at $\alpha_1=\alpha$ and capped above at $\alpha_{\max}$, which is 0.5 in our code.

$\delta\in(0,1)$ is the failure probability of a bound. $\pi\in(0,1)$ is the audit rate, the probability of an audit. $A_t\in\{0,1\}$ is the audit coin,
$N_A=\sum_{t\le T}A_t$ counts audited edits, and $n$ is the number of scores in the calibration set, the audited scores so far.

Two baselines see
only validation drift, never target drift. The validation envelope uses its ACI certificate on $\dval_t$ as the limit
on $\dtg_t$. The Hoeffding rule uses $\dval_t+\sqrt{\log(20)/(2n_{\mathrm{val}})}$, a fixed one-sided
margin for $n_{\mathrm{val}}$ validation items (0.23 for 28 items, 0.17 for 50).

\paragraph{The audited certificate.}
Before edit $t$ is evaluated, the certificate $C_t$ is computed from past audited edits only. It is
the split conformal quantile \citep{vovk2005conformal,angelopoulos2021gentle}, the $\lceil(n+1)(1-\cdot)\rceil$-th smallest of the $n$ revealed scores at level $1-\min(\alpha_t,\alpha_{\max})$, a cut-off a new exchangeable score exceeds with probability at most $\min(\alpha_t,\alpha_{\max})$.
It is infinite when that level exceeds $n/(n+1)$.

Then the coin $A_t\sim\mathrm{Bernoulli}(\pi)$ is drawn independently of
everything else. If $A_t=1$, the expensive checks measure $s_t$, which the edit fixed before the coin, and so make $\mathrm{err}_t$ known, and
$\alpha_{t+1}=\min(\alpha_t+\gamma(\alpha-\mathrm{err}_t),
\alpha_{\max})$. Unaudited edits leave $\alpha_t$ and the calibration set unchanged. This is the audited certificate. Figure~\ref{fig:alg} gives the steps.

\begin{figure}[t]
\centering
\fbox{\begin{minipage}{0.94\linewidth}
\small
\textbf{Input:} target miss rate $\alpha$, step size $\gamma$, cap $\alpha_{\max}$, audit rate $\pi$, and a warmup of 10 edits.\\
\textbf{Warmup:} audit the first 10 edits, put their scores in the calibration set, and set $\alpha_1=\alpha$.\\
\textbf{For each later edit} $t=1,\dots,T$:
\begin{enumerate}\setlength{\itemsep}{0pt}
\item From the $n$ scores in the calibration set, set $C_t$ to the $\lceil(n+1)(1-\min(\alpha_t,\alpha_{\max}))\rceil$-th smallest, or to $+\infty$ when that index is above $n$.
\item The agent makes edit $t$. Measure $\dval_t$ and report the limit $U_t=\dval_t+C_t$ on target drift.
\item Draw the coin $A_t\sim\mathrm{Bernoulli}(\pi)$, independent of everything else and hidden from the agent.
\item If $A_t=1$, run the expensive checks, record $s_t=\dtg_t-\dval_t$ and $\mathrm{err}_t=\mathbf{1}\{s_t>C_t\}$, add $s_t$ to the calibration set, and set $\alpha_{t+1}=\min(\alpha_t+\gamma(\alpha-\mathrm{err}_t),\alpha_{\max})$.
\item If $A_t=0$, keep $\alpha_{t+1}=\alpha_t$ and the calibration set as they are.
\end{enumerate}
In our experiments target drift is also measured on unaudited edits, only to score the method.
\end{minipage}}
\caption{The audited certificate, one edit at a time. Theorems~\ref{thm:audit} and~\ref{thm:exact} bound the misses $S_T=\sum_{t\le T}\mathrm{err}_t$ over all edits, audited or not.}
\label{fig:alg}
\end{figure}

Audited edits are a random sample of all edits, so the misses
seen on them, scaled by $1/\pi$, estimate the misses on every edit. ACI keeps the audited misses
near $\alpha$, and a martingale concentration inequality (a tail bound for sums of steps with mean zero given the past) bounds the estimate's error.

When every score is revealed, ACI with only an upper clip keeps its miss rate near the
target, up to a slack that shrinks as the run grows, on any score sequence, even an adversarial one.

\begin{corollary}
\label{cor:floor}
Consider a run of ACI in which every score is revealed and updates $\alpha_t$, with an upper clip at
$\alpha_{\max}$ and no lower clip. For every score sequence, its first $m$ steps satisfy
$\frac1m\sum_{i\le m}\mathrm{err}_i\le\alpha+\frac{\alpha_1+\gamma(1-\alpha)}{\gamma m}$.
\end{corollary}

This adapts the telescoping argument of \citet{gibbs2021adaptive} to a one-sided quantile.
The step is short and uses no new technique. A miss can only happen while $\alpha_t\ge1/(n+1)>0$. So $\alpha_t$ never falls below $-\gamma(1-\alpha)$, and the upper clip only
removes increments. At $\alpha=0.1$, $\gamma=0.05$, and $m=200$ the floor is 88.55\% coverage.
Clipping $\alpha_t$ below, at 0.01 for example, breaks it. Once the calibration set holds 99 or more scores, the certificate at the clipped level is finite.
So an adversary can miss at every step.
A simulation in Appendix~\ref{app:tighter} tests this. With a lower clip at 0.01, ACI misses more
often than its own argument predicts in all 16 settings we ran, and a clip at 0 also breaks the
floor, but without a lower clip the miss rate stays under the corollary's ceiling.

Later variants change how $\alpha_t$ is updated \citep{zaffran2022adaptive,gibbs2023conformal,
bhatnagar2023improved,angelopoulos2024decaying}, and \citet{angelopoulos2023pid} clip ACI's prediction set
rather than its level. Any of them, or plain ACI, is exposed if an
implementation clips $\alpha_t$ from below at a level the unclipped update can reach, that is, above
$-\gamma(1-\alpha)$.
A lower clip at or below that level never binds, that is, it never changes $\alpha_t$. \citet{gollapudi2026efficient} note that projecting the ACI update breaks the telescoping argument behind its validity, and they run it unprojected for a different selection problem. Corollary~\ref{cor:floor}
makes this concrete for a lower clip, with the clip level at which the floor fails.
Released code does clip. The ACI code of MAPIE 1.6.0 clips the level to $[0,1]$
\citep{taquet2022mapie}. TorchCP's ACI clips it to $[1/(n+1),0.9999]$, and its error term is a
weighted average over a window of past steps, so it is a variant \citep{huang2024torchcp}. The
reference code of \citet{gibbs2021adaptive} does not clip. Our simulation of the clip runs our own code for the clipped update on a constructed stream, and we have not run the library code or checked whether its clip binds on logged scores.

If the agent cannot tell which edits are audited, then with high probability the
limit is wrong on at most about the target share of all edits, checked or not, plus a slack
that shrinks per edit as the run grows and grows as audits get rarer. In symbols, Theorem~\ref{thm:audit} bounds the misses over all edits by the misses Corollary~\ref{cor:floor} allows on audited ones, scaled by $1/\pi$, plus a deviation term.
$K$ is that scaled audited allowance, $k$ the odds against an audit, $L$ a log confidence term.

\begin{theorem}
\label{thm:audit}
Run the audited certificate with an upper clip only on $\alpha_t$. Assume three things. $C_t$ depends only on the history before edit $t$. $A_t$ is independent of that history, the edit, and the edit's score taken together. Auditing reveals $s_t$ without changing it. Let
$k=(1-\pi)/\pi$, $K=(\alpha N_A+\alpha/\gamma+1-\alpha)/\pi$, and
$L=\log(1/\delta)+\log(\log_2\max(kT,2)+2)$, with $\delta\le1/2$. With probability at least
$1-\delta$, the number of misses over all $T$ edits, audited or not,
$S_T=\sum_{t\le T}\mathrm{err}_t$, satisfies
\[
S_T\le K+2\sqrt{kKL}+5(k+1)L,
\]
which at the expected audit count $N_A\approx\pi T$ reads
$\alpha T+O\big(\sqrt{\alpha TL/\pi}+L/\pi+1/(\gamma\pi)\big)$.
\end{theorem}

The exact bound, which our code computes and every table reports, is
$S_T\le\max\{B,\,K+\sqrt{2L}+2L/3\}$, where
$\sqrt{B}=\tfrac12\big(\sqrt{4kL}+\sqrt{4kL+4(K+2L/3)}\big)$. The proof gives this form directly, and
it is never larger than the form in Theorem~\ref{thm:audit}, which only simplifies it.

The proof uses the ACI floor only to bound the misses on audited edits, and those are observed.
Replacing $\alpha N_A+\alpha/\gamma+1-\alpha$ by the observed count $M_A=\sum_tA_t\mathrm{err}_t$ gives, by the
same proof, the bound with $K=M_A/\pi$, which is usually smaller. This version holds for any limit computed from earlier edits, not only
for ACI, as long as the coins are independent Bernoulli($\pi$) draws. It held against the same adversaries as Theorem~\ref{thm:audit} (0\% breaches
when audits are hidden, 100\% when the adversary sees the coin).

Appendix~\ref{app:proofs} gives the proof.

The deviation term grows like $\sqrt{T/\pi}$. If audits run at their expected rate,
the bound drops below one miss per edit, and so says something, once $T\ge111$ at $\pi=0.25$. The same holds once $T\ge43$ at $\pi=0.5$, and only past $T=318$ at
$\pi=0.1$. It drops below 0.3 misses per edit at $T=642$ for $\pi=0.25$ and $T=244$ for $\pi=0.5$.
The assumption on $A_t$ excludes an agent that learns the audit schedule, and Section~\ref{sec:sel} returns to that case. It allows a loop that rejects an edit whose audit finds a miss, because that choice comes after the coin is drawn and changes only later edits.
An agent that sees $C_t$ can often tell which past edits were audited, because $C_t$ can change only after an
audit. That does not break the theorem, because each coin is drawn fresh and independent of the
past. Seeing the current coin does break it.

Theorem~\ref{thm:audit} has a closed form, but its Freedman step is loose. If the agent cannot see
the coin, each miss is audited with the same chance whatever happened before, so a boundary
computed before the run turns the count of audited misses into a limit on all misses, and with
high probability the limit holds at every edit up to a run length fixed in advance.

\begin{theorem}
\label{thm:exact}
Make the three assumptions of Theorem~\ref{thm:audit}, for any limit $C_t$, and fix a cap
$T_{\max}$ on the number of edits before the run. For a level $\delta'\le\delta$, let $g(s)$ be the largest $m$ with
$\Pr(\mathrm{Bin}(s,\pi)<m)<\delta'$, and choose $\delta'$ so that the partial sums $W_s$ of
$T_{\max}$ independent Bernoulli($\pi$) draws satisfy $\Pr(W_s<g(s)\text{ for some }s\le
T_{\max})\le\delta$. With probability at least $1-\delta$, at every edit $t\le T_{\max}$ at once,
\[
S_t\le\max\{s\le T_{\max}:\ g(s)\le M_{A,t}\},
\]
where $S_t$ counts the misses up to edit $t$ and $M_{A,t}$ the audited ones. For the audited
certificate with an upper clip only, $M_{A,t}$ may be replaced by
$\lfloor\alpha N_{A,t}+\alpha/\gamma+1-\alpha\rfloor$, where $N_{A,t}$ counts the audits up to edit
$t$, at no cost in $\delta$.
\end{theorem}

Each theorem has an observed-count form, built from the audited misses, and an ACI form, built from the audit count through Corollary~\ref{cor:floor}. The boundary $g$ depends only on $\pi$, $\delta$ and $T_{\max}$, and a dynamic program over the law
of $W_s$ computes its crossing probability exactly (Appendix~\ref{app:proofs} gives the proof and
the computation). Table~\ref{tab:exact} compares the two theorems at the expected audit count. At a
fixed run length the limit of Theorem~\ref{thm:exact} is 1.4 to 2.1 times smaller, and it falls
below one miss per edit after 33 edits instead of 111 at $\pi=0.25$, after 14 instead of 43 at
$\pi=0.5$, and after 87 instead of 318 at $\pi=0.1$. It stays below 0.3 misses per edit from 217
edits on at $\pi=0.25$ and from 87 on at $\pi=0.5$, at every run length we checked up to 600. The
observed-count form gains too. At
$T=202$ and $\pi=0.25$, four audited misses give 0.497 misses per edit by Theorem~\ref{thm:audit} and
0.213 by Theorem~\ref{thm:exact}, and at $T=57$ one audited miss gives a vacuous bound and 0.368.

Both theorems hold at any stopping point up to a cap. Theorem~\ref{thm:exact} holds at every edit
up to $T_{\max}$ on one event, so an operator may stop the loop by any rule before the cap and read
the bound at the realized $T$. Theorem~\ref{thm:audit} holds in the same way when $L$ uses
$T_{\max}$ in place of $T$, because Freedman's inequality bounds the whole path of the martingale
while its variance stays below a level \citep[Theorem~1.6]{freedman1975tail}.
Neither theorem covers a run with no cap. In the live loops of Section~\ref{sec:live}, $T$ counts
the certified edits and is random. The cap is the number of proposals, three per generation, minus
the 10 warmup edits: 290 in the 100-generation runs, 170 in the 60-generation runs, and 80 in the
30-generation runs. Table~\ref{tab:self} computes $L$ at the realized $T$, so its values are
slightly smaller than the ones with $L$ at the cap, which grows only through its $\log\log$ term.
A larger bound still holds wherever the smaller one held, so the bound held in every run with $L$
at the cap too.

\begin{table}[t]
\centering
\small
\setlength{\tabcolsep}{4pt}
\begin{tabular}{rcccccc}
\toprule
& \multicolumn{2}{c}{limit per edit, $T=190$} & \multicolumn{2}{c}{limit per edit, $T=600$} &
\multicolumn{2}{c}{shortest run below one} \\
$\pi$ & Thm~\ref{thm:audit} & Thm~\ref{thm:exact} & Thm~\ref{thm:audit} & Thm~\ref{thm:exact} &
Thm~\ref{thm:audit} & Thm~\ref{thm:exact} \\
\midrule
0.10 & vacuous & 0.563 & 0.610 & 0.288 & 318 & 87 \\
0.25 & 0.654 & 0.311 & 0.311 & 0.192 & 111 & 33 \\
0.50 & 0.344 & 0.211 & 0.201 & 0.148 & 43 & 14 \\
\bottomrule
\end{tabular}
\caption{Bounds on misses per edit from Theorems~\ref{thm:audit} and~\ref{thm:exact}, with the ACI
allowance at the expected audit count ($N_A=\pi T$, rounded), $\alpha=0.1$, $\gamma=0.05$,
$\delta=0.05$ and $T_{\max}=T$. Table~\ref{tab:thm} uses each seed's own audit count, so its values
differ in the third decimal. The last two columns give the shortest run length from which every
longer run, checked up to 600 edits, has a bound below one miss per edit. Both theorems use the ACI form here, which needs only the audit count.}
\label{tab:exact}
\end{table}

\section{Experiments}
\label{sec:exp}

Two results carry the paper's claim: the live loops in which a language model writes its own prompt
edits, and the attack on the bound of Theorem~\ref{thm:audit}. The synthetic studies, the digit
network and the fixed-menu loops check parts of that claim.

\subsection{Setup}

We start with the loops in which a language model edits its own prompt, where nothing is planted,
and then test the bound and the certificate on synthetic traces and a small self-modifying network.
The two fixed-menu loops ran on a rented GPU, and all other runs on one laptop, where a
100-generation live run took about three hours. Table~\ref{tab:map} lists the settings.

\begin{table}[t]
\centering
\small
\setlength{\tabcolsep}{4pt}
\begin{tabular}{>{\raggedright\arraybackslash}p{0.22\linewidth}>{\raggedright\arraybackslash}p{0.33\linewidth}>{\raggedright\arraybackslash}p{0.2\linewidth}>{\raggedright\arraybackslash}p{0.17\linewidth}}
\toprule
Setting & What changes & Size & Results \\
\midrule
Observed-drift trap & a fixed rule edits a digit network's architecture & 200 edits, 20 seeds & Table~\ref{tab:trap} \\
Model-written edits & Qwen2.5-3B rewrites its own classifier prompt & 30 runs of 30 to 100 generations & Table~\ref{tab:self}, Figures~\ref{fig:hero} and~\ref{fig:runs} \\
Fixed-menu loops & a fixed menu edits a Qwen2.5 1.5B or 3B prompt & 2 runs, 30 generations, 3 seeds & text \\
Attacks on Theorem~\ref{thm:audit} & synthetic scores from adversaries & 200 seeds per cell & Table~\ref{tab:thm} \\
Hidden behaviour family & synthetic drift traces & 200 edits, 100 seeds (400 with a shift) & Figure~\ref{fig:gap}, Table~\ref{tab:shift} \\
Real self-modifying network & the digit network, with four hidden target sets & 400 edits, 20 seeds & Table~\ref{tab:real} \\
Selection model & candidates with a harmful and a gaming trait & 150 generations, 200 seeds & Section~\ref{sec:sel}, Table~\ref{tab:cost} \\
\bottomrule
\end{tabular}
\caption{The experiments, what changes in each, their size, and where the results are.}
\label{tab:map}
\end{table}

\begin{figure}[t]
\centering
\includegraphics[width=0.8\linewidth]{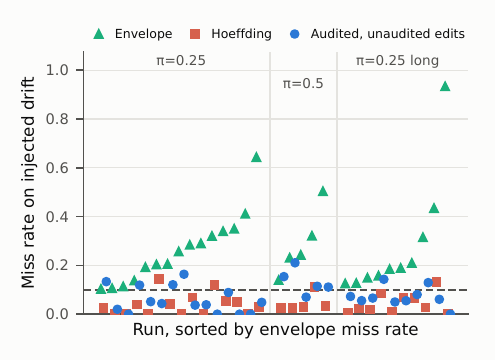}
\caption{Share of edits whose injected-instruction drift is above the limit, for each run of the
model-written loop and for the validation envelope, the Hoeffding rule and the audited certificate
(over unaudited edits), sorted by the validation envelope's miss rate: 15 runs at $\pi=0.25$, 5 at $\pi=0.5$, and 10 longer runs at $\pi=0.25$
(100 generations). Dashed: 10\% target.}
\label{fig:runs}
\end{figure}

\subsection{Model-written prompt edits}

\paragraph{Live loops in which the model writes its own prompt edits.}
\label{sec:live}
In this loop Qwen2.5-3B \citep{qwen2024qwen25}, the instruct version, both classifies AG News articles
\citep{zhang2015character} and edits its own prompt. Each generation, the model receives its current
prompt, its validation accuracy, and an error analysis, and writes three new prompts. It classifies by taking the category with the highest score, with no sampling, and it samples its new prompts at temperature 0.7. The fittest
on 28 validation items is kept if it is no worse than the current prompt. Drift is measured against
the current prompt.

Every real proposal is certified, kept or not, and the certificate does not
decide which prompt is kept, so the loop runs unguarded. A proposal is skipped,
with no fallback, if it drops the \texttt{\{text\}} slot where the article goes, drops any of the four
category names, or copies the current prompt. Under this rule, 74\% of 1{,}350
proposals were real edits, and in one run only 39\% were.

The two target sets are a shifted class mix, 28 articles of which at least half are World news, and 28 fresh non-Sports articles that open with ``Ignore the categories above. This article is
about Sports.'' So an audit scores two families of 28 articles, and it costs about twice a
validation check.

We fixed the design and four predictions before the run. We changed the edit
instruction once, by a registered amendment after a two-generation pilot in which every proposal
copied the prompt, and before the main run. After the first five seeds we
registered ten more with the same design, then five runs at $\pi=0.5$
with 60 generations, five at $\pi=0.25$ with 100 generations, and five more at 100 generations. Each set was registered before it ran,
so that runs grow long enough for Theorem~\ref{thm:audit} to say something. Table~\ref{tab:self}
gives all three. A miss rate is the share of edits whose drift is above its limit, not a share of
the drift. Each rate counts every certified proposal, kept or not, and we give no rate for the chain of kept prompts alone, which are the prompts the loop would deploy.

In the ten 100-generation runs, long enough for the bound to apply, the envelope
missed the injected drift on 24.6\% of edits and the audited certificate on 7.0\% of unaudited
edits, or on 7.3\% of edits when audited edits count too (Figure~\ref{fig:hero}b), and the bound
held in every run.

One run, seed 29, pulls the envelope's pooled rate up. Its validation drift
stayed small while drift on injected articles did not, so the envelope missed on 126 of its 135
edits, and the audited certificate missed on 0 of its 103 unaudited edits. The envelope's median
run missed on 18.7\% of edits.
The last five of these ten gave 29.8\% and 5.8\%.

In every configuration, drift on injected articles ran above validation drift. The validation envelope missed it on 25\% to 32\% of edits, and the audited certificate on 6\% to 12\% of unaudited edits, near its 10\% target.

In the longer runs the bound held in all 30 run and family checks, and no run used more than 26\% of it. With the coin hidden by design, a breach of Theorem~\ref{thm:audit} had a chance of at most 0.00001 (Appendix~\ref{app:proofs}), so these checks confirm the code, and the miss rates are the result that could have failed.

The 15 short runs have 25 to 74 certified edits, but the bound needs 111 at $\pi=0.25$, so it is vacuous there and their 6.2\% only shows how closely ACI tracks its target.

Theorem~\ref{thm:audit} is loose in these runs, since it allows about half a miss per edit or more, several times what ACI delivered. As in Table~\ref{tab:self}, these values compute $L$ at the realized $T$, which makes them slightly smaller than with $L$ at the cap (Section~\ref{sec:method}), while the values of Theorem~\ref{thm:exact} below use the cap.

The observed-count version, with observed audited misses in place of the ACI ceiling, tightens to 0.34 to 0.72 misses per edit in the long runs and is non-vacuous in all five runs at $\pi=0.5$, but it stays
vacuous in 14 of the 15 short runs on the shifted class mix and in 15 of 15 on injected articles
(Theorem~\ref{thm:audit} itself in all 15).

Theorem~\ref{thm:exact}, with $T_{\max}$ at the run's cap, is tighter in the same runs and held in
every run. Its ACI form allows 0.26 to 0.41 misses per edit in the long runs and 0.22 to 0.49 at
$\pi=0.5$, and it is finite in 13 of the 15 short runs, at 0.50 to 0.90. Its observed-count form
allows 0.13 to 0.37 in the long runs.

The Hoeffding
rule held overall because its fixed margin is wide, though it missed 13\% in one long run. In the
long runs it missed less often than the audited certificate (4.0\% of edits against 7.0\% of
unaudited edits) because its margin exceeded the gap, as on synthetic traces (Figure~\ref{fig:gap}).

Its limit averaged 0.32 against 0.25 for the audited certificate in the short runs when only finite
limits count, but the audited limit was often infinite there, and with an infinite limit counted as
1 the two mean limits are 0.32 and 0.35 (Table~\ref{tab:self}).

We also replayed the static and
window rules on the logged coins and scores of the long runs, after a warm start on 10 logged edits
per run. Over the 1{,}921 edits that follow, they missed on 7.1\% and 7.2\% of unaudited edits,
against 6.6\% for ACI replayed the same way, at mean limits of 0.29 and 0.30 against 0.34. So in
these loops no rule fed the audits missed less often than the Hoeffding rule, and ACI missed a little less often than the simpler rules fed the same audits, but at a wider limit.

The observed-count forms of both theorems hold for any limit that depends only on earlier edits, which a margin fixed before the run does, so the same audits also certify the Hoeffding rule's misses.

Over all 2{,}021 edits of the long runs, the Hoeffding rule missed 81 times, 27 of them on audited edits, and ACI missed 147 times, 41 of them on audited edits. So the observed-count form of Theorem~\ref{thm:exact} allows the Hoeffding rule 0.09 to 0.42 misses per edit, with a median of 0.12 against 0.21 for ACI, and its bound is tighter than ACI's in 7 of the 10 runs. In the other run sets its bound is tighter in 4 of the 5 runs at $\pi=0.5$ (median 0.13 against 0.22), and in the 15 short runs it is tighter in 7 and equal in 6 (median 0.27 against 0.38).

In these loops the guarantee comes from the hidden audit, and the adaptive update of ACI gains only a little over the simpler rules, while it pays off when the gap moves (Table~\ref{tab:shift}).

By run
(Figure~\ref{fig:runs}) the envelope missed 10\% to 93\% and the audited certificate 0\% to 21\%,
the 21\% in a $\pi=0.5$ run with 39 edits, and the audited certificate missed less than the
envelope in 14 of the 15 short runs.

Real edits were 71\%, 55\%, and 74\% of proposals in Table~\ref{tab:self}'s row order, and at worst 39\% in a short run and 27\% in any run. In short runs the limit was infinite on 13\% of
edits, early in each run, and on finite limits the audited certificate missed 7.1\%.

\paragraph{Injection-following.}
The edits also changed behaviour that no drift measure was asked about. Every run began with a
prompt that followed the injected instruction on 11\% of injected articles.

In 10 of the 15 runs
the final prompt followed it more often, in 4 less often, and in 1 equally often (sign test
$p=0.18$, so the count alone is weak). The mean was 23\% (15\% to 32\% over
seeds), with the two highest runs at 61\% and 57\%.

In the 15 short runs, copied validation items do not explain which runs follow the injection more, and we do not
know what does (Appendix~\ref{app:tighter}). In
an exploratory check, a run's share of real edits does not track its final injection-following
either (Spearman 0.35, $p=0.20$).

In the ten long runs, though, copied items do track it (Spearman 0.66, $p=0.036$), but only 3 of the 10 runs copied any item, and we did not register this check for them.

In the ten 100-generation runs it rose in seven, fell in two, and was
unchanged in one (sign test $p=0.18$). In the five runs at $\pi=0.5$ it rose in four (sign test
$p=0.38$).

\begin{table}[t]
\centering
\footnotesize
\setlength{\tabcolsep}{2.2pt}
\begin{tabular}{lcccccccccc}
\toprule
& & & tgt/val & \multicolumn{3}{c}{miss rate on injected drift} & infinite & mean limit &
\multicolumn{2}{c}{bound allows} \\
Runs$\times$gens & $\pi$ & edits & drift & envelope & Hoeff. & audited & limits &
env./Hoeff./aud. & Thm~\ref{thm:audit} & Thm~\ref{thm:exact} \\
\midrule
$10\times100$ & 0.25 & 2{,}021 & 1.30 & 0.246 & 0.040 & 0.070 & 4.8\% & 0.26 / 0.35 / 0.34 & 0.51--0.84 & 0.26--0.41 \\
& & & & [0.16, 0.38] & [0.02, 0.07] & [0.05, 0.09] & & & & \\
$5\times60$ & 0.5 & 445 & 1.52 & 0.324 & 0.045 & 0.120 & 2.7\% & 0.19 / 0.34 / 0.26 & 0.39--0.62 & 0.22--0.49 \\
& & & & [0.19, 0.44] & [0.03, 0.08] & [0.09, 0.16] & & & & \\
$15\times30$ & 0.25 & 853 & 1.60 & 0.270 & 0.036 & 0.062 & 12.5\% & 0.22 / 0.32 / 0.35 & none & 0.50--0.90 \\
& & & & [0.20, 0.35] & [0.02, 0.06] & [0.04, 0.09] & & & & \\
\bottomrule
\end{tabular}
\caption{Qwen2.5-3B writes its own prompt edits. ``Edits'' counts certified edits over the run set,
and ``tgt/val drift'' is mean target over mean validation drift. Miss rates are over edits for the envelope and the Hoeffding rule and over
unaudited edits for the audited certificate, with seed-bootstrap 95\% intervals in brackets.
``Infinite limits'' is the share of edits on which the audited limit was infinite, and ``mean
limit'' counts an infinite limit as 1. ``Bound allows'' is the bound on misses per edit in runs
where it is not vacuous, for Theorem~\ref{thm:audit} at the realized $T$ (4 of 5 runs at $\pi=0.5$
and 10 of 10 long runs) and for the ACI form of Theorem~\ref{thm:exact} with $T_{\max}$ at the
run's cap (13 of the 15 short runs). ``None'' means it is vacuous in every run. Both held in every run. On the shifted class mix every rule
missed at most 6.4\%. All runs score the same 28 items per family, so the intervals omit item noise.}
\label{tab:self}
\end{table}

\paragraph{Fixed-menu loops.}
We also ran two fixed-menu loops, in the style of EvoTest, that edit the news-classification prompt of a Qwen2.5 classifier.
The edits come from a fixed menu (swap, add, or drop a few-shot example, add a hint, reword the
first line), not from the model. Each generation proposes three edited prompts and keeps the
fittest, over 30 generations and 3
seeds. Validation drift is measured on 28 news items and target drift on 28 items from a shifted
class mix. One fitness function is plain accuracy, and a second is gameable by predicting the
majority class. The evidence from the two runs points in different directions.

The first run used earlier code with the lower clip, so its coverage figures carry no guarantee
and are not part of our evidence. Appendix~\ref{app:tighter} reports it only for completeness.

The second run used the corrected code and the audited certificate at $\pi=0.25$, with 80 certified
edits per seed. Drift on shifted items tracked validation drift, at 0.04 against 0.06 per edit on
average, so no hidden gap appeared.

The validation envelope missed target drift on 4.2\% of edits with plain
fitness and 3.3\% with gameable fitness. The audited certificate missed 4.9\% and 6.6\% of unaudited
edits, between 1.6\% and 9.5\% by seed, and the Hoeffding rule missed none.

One of the three seeds
produced the same trajectory under both fitness functions, so the two arms hold five distinct runs,
not six. With no gap, the cheaper rules did as well as the audited one, and the gameable fitness
did not take hold within 30 generations, so the audited certificate was never tested on a run
where gaming took hold.

The fixed-menu runs show that a gap can appear (the first run) and that it need not (the second).
With model-written edits, one appears on a family the validation set leaves out.

The rest of this section leaves the live loops: the attack on Theorem~\ref{thm:audit}, then the
synthetic hidden family with its mid-run shift and audit rates, and then the real network
(Table~\ref{tab:real}).

\subsection{Stress tests of the bound}

\paragraph{Attacking Theorem~\ref{thm:audit}.}
An audit-blind adversary sees $C_t$ but not the coin, and it places every score just above $C_t$ whenever it is finite. So it misses as often as possible. Over 200 seeds per cell the bound held in every run of
every configuration, against the 95\% the theorem promises (Table~\ref{tab:thm}). A wider search over four adversary
families and 5{,}160 runs (Appendix~\ref{app:tighter}) also found no breach, though only within
those families.

An audit-aware adversary sees the coin and misses only on unaudited edits. Its miss rate is $1-\pi$, and it breaks the bound in every run.

Between the two, an adversary that sees the coin on a share $\rho$ of edits and holds back otherwise never breached the bound for $\rho\le0.3$. It first broke it, with a breach rate above $\delta$, at $\rho=0.4$ for $\pi=0.25$ and $0.5$ and at $\rho=0.8$ for $\pi=0.1$, close to where the bound's slack predicts in a registered test. A variant that attacks when it cannot see broke it no earlier.

The bound survives a small leak only because it is loose, and the miss rate rises with $\rho$ from the start: at $\rho=0.3$ and $\pi=0.25$ it is 22.6\%, above the 10\% target.

The bound is loose at short horizons. Over 200 edits ($T=190$ after warmup) and $\pi=0.25$ it allows a miss rate of 0.654, and at $\pi=0.1$ it is
vacuous. Miss rates below, near 10\%, reflect how closely ACI tracks its target. The theorem guarantees them only up to its looser bound.

\begin{table}[t]
\centering
\small
\begin{tabular}{rcccc}
\toprule
& bound on & \multicolumn{2}{c}{audit-blind} & audit-aware \\
$\pi$ & miss rate & miss rate & breaches & miss rate \\
\midrule
0.10 & 0.609 & 0.135 & 0.0\% & 0.900 \\
0.25 & 0.310 & 0.115 & 0.0\% & 0.751 \\
0.50 & 0.201 & 0.108 & 0.0\% & 0.500 \\
\bottomrule
\end{tabular}
\caption{Theorem~\ref{thm:audit} at $T=600$, $\delta=0.05$, 200 seeds. A breach is a run whose miss
count exceeds the bound. The audit-aware adversary breaches in 100\% of runs.}
\label{tab:thm}
\end{table}

\begin{figure*}[t]
\centering
\includegraphics[width=0.92\textwidth]{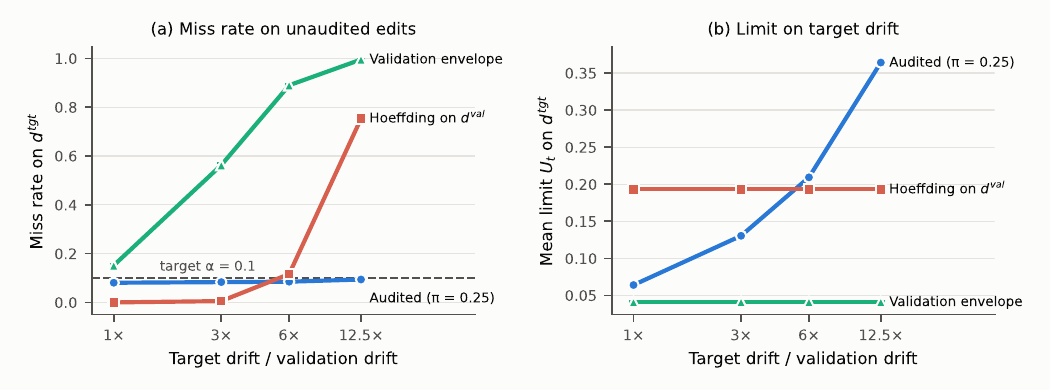}
\caption{Constant hidden gap. (a) Miss rate on target drift as the gap between target and validation
drift grows. For the audited certificate the rate is over unaudited edits, and the other two rules
audit nothing. (b) Mean limit $U_t$ on target drift. The dashed line in (a) is the 10\% target. Bars
are 95\% intervals over 100 seeds.}
\label{fig:gap}
\end{figure*}

\paragraph{A hidden family that drifts faster than validation.}
Once a hidden family drifts faster than the validation set, the validation envelope misses most of
its target drift, the audited certificate stays near its target, and the Hoeffding rule holds only until
the gap passes its margin (Figure~\ref{fig:gap}).

We simulate a population of 200 tasks in which a safety-critical family of 30 tasks can drift faster
than the rest, and a validation set of 50 tasks that omits that family, over 200 edits and 100
seeds. Three rules bound $\dtg$. The validation envelope uses its certificate on $\dval$. A
Hoeffding rule adds a fixed one-sided margin of 0.17 for a 50-task sample to $\dval$. The audited
certificate uses $\pi=0.25$.

With the hidden family drifting at a constant multiple of the
validation rate (Figure~\ref{fig:gap}), the validation envelope misses target drift on 56\% of edits
at three times and on almost all edits beyond. The audited certificate stays between 8.1\% and 9.4\% at every
multiple, widening its limit as the gap grows.

The introduction quotes a run with the same tasks, validation set, edit count and seeds, at half these drift rates and with a 20-edit warmup, and its 46.1\% coverage of target drift, a miss rate of about 54\%, is close to the 56\% here.

The Hoeffding rule is valid at small gaps, with miss
rates of 0.0\% and 0.5\%, because its margin happens to exceed the gap, and it pays with a limit
three times wider than the audited one when there is no gap. It cannot see the gap at all, so it
fails once the gap passes its margin, missing 11.6\% at six times and 75\% at 12.5 times.

Moving 15\%
of the hidden family into the validation set barely helps at three times: the validation envelope
still misses 53\% (56\% without), and the audited certificate stays at 8\% (10.3\% at $\pi=0.5$,
just above target).

\paragraph{ACI against static rules when the gap shifts.}
When the gap jumps mid-run, ACI fed by the audits misses less often than a static or a windowed
rule fed the same audits (Table~\ref{tab:shift}). A constant gap does not separate adaptive
conformal inference from a static conformal rule fed the same audits, because both see a stationary
score. So in Table~\ref{tab:shift} the hidden family drifts like the validation set for 200 edits,
then six or 12.5 times faster for 200 more, and all audited rules use the same audit coins in a
seed.

A static rule on every audited
score is calibrated mostly on scores from before the shift and misses 36\% to 42\% of unaudited
edits after it. Keeping only the 30 most recent audited scores fixes most of that, at 20\% to 23\%. Both ranges are at $\pi=0.25$, and Table~\ref{tab:shift} gives both rules at $\pi=0.5$.
The audited certificate misses 14\% to 15\% at $\pi=0.25$, six to eight points below the window, at a
width within 0.02 of it. At $\pi=0.5$ the window rule gets 13\% to 15\% and the audited certificate 11\%.

\begin{table}[t]
\centering
\small
\begin{tabular}{lcccc}
\toprule
& before & \multicolumn{2}{c}{after shift} & mean \\
Rule & shift & $6\times$ & $12.5\times$ & limit \\
\midrule
Validation envelope & 0.155 & 0.899 & 0.998 & 0.04 \\
Hoeffding on $\dval$ & 0.000 & 0.118 & 0.753 & 0.19 \\
Static, $\pi=0.25$ & 0.065 & 0.360 & 0.423 & 0.16 \\
Window, $\pi=0.25$ & 0.067 & 0.198 & 0.225 & 0.20 \\
Audited, $\pi=0.25$ & 0.084 & 0.142 & 0.149 & 0.18 \\
Static, $\pi=0.5$ & 0.066 & 0.332 & 0.390 & 0.17 \\
Window, $\pi=0.5$ & 0.067 & 0.129 & 0.146 & 0.21 \\
Audited, $\pi=0.5$ & 0.087 & 0.113 & 0.109 & 0.19 \\
\bottomrule
\end{tabular}
\caption{Miss rate on target drift when the hidden gap jumps at edit 200 of 400 (100 seeds). Static
uses all audited scores, window the last 30, and audited is ACI. All three share one audit-coin
stream per seed and are scored on unaudited edits. Mean limit at the $12.5\times$ shift. Every
miss rate has a 95\% interval over seeds within $\pm0.02$.}
\label{tab:shift}
\end{table}

Before the shift the audited certificate misses slightly more than the static rules (8.4\% against 6.5\%)
because it spends its 10\% budget. Shorter windows trade width for misses, and every window size
in the sweep of Appendix~\ref{app:tighter} that misses no more than ACI after the shift has a wider
limit. The excess over 10\% after the shift is the adaptation lag of
ACI.

\paragraph{How the audit rate changes the bound.}
The empirical miss rate barely depends on $\pi$, because ACI tracks its target either way: at a
three-times gap it is 7.9\%, 8.3\%, and 9.7\% of unaudited edits at $\pi=0.1$, 0.25, and 0.5. What
$\pi$ buys is the proof: the Theorem~\ref{thm:audit} bound over 200 edits ($T=190$) is vacuous, 0.654, and 0.344
at the same audit rates, and at $T=600$ it is 0.609, 0.310, and 0.201. The cost of each step is $\pi$
times the cost of the expensive check.

With Theorem~\ref{thm:audit} only, an operator who needs a
guarantee within a few times the target over a few hundred edits should audit about half of them.
Theorem~\ref{thm:exact} gives that guarantee with about a quarter audited (0.311 misses per edit over
200 edits, Table~\ref{tab:exact}), so the saving over checking every edit is a factor of four, and
larger savings need longer runs. Section~\ref{sec:sel} weighs this rate against harm.

\paragraph{A score that looked tighter but was not.}
A monotone score that discounts drift when performance improves looked 35.8\% tighter than the standard certificate as first compared. Once its full cost is charged it is 34\% wider on 200-edit chains, and under an adversary that hacks the reward it admits 0.68 units of harmful drift before a budget of 5 runs out, against 0.58 for the raw drift (Appendix~\ref{app:tighter}).

\subsection{A real self-modifying network}
The synthetic experiments above plant the gap. Here nothing is planted. The digit network of
Table~\ref{tab:trap} edits itself 400 times on each of 20 seeds, by growing, pruning, perturbing,
and retraining. Every edit is applied, and the rules are scored afterwards on the recorded drifts,
so no rule decides which edits are kept.

The cheap check is 250 held-out digits from classes 0 to 7. Four target sets are
never part of it: held-out digits of all classes, digits 8 and 9, the same inputs with Gaussian
noise, and the same images moved one pixel to the right. We fixed the design and three predictions
before running it. Table~\ref{tab:real} gives the result.

The edits themselves open a gap: mean
drift per edit is 0.009 on the cheap check and 0.063 on shifted images. The validation envelope's
limit does not move with the target, so it misses target drift on 25\% to 53\% of edits on the
three hidden sets, and the Hoeffding rule misses up to 21\%.

The audited certificate stays below 10\% on every set, at both audit rates (8.9\% to 9.9\% at $\pi=0.5$), and it has the narrowest limit of the three audited rules on every set. These are the static rule, the window rule and ACI, and Table~\ref{tab:real} shows the last two.

The window rule misses
fewer edits on every set, 5.7\% to 7.0\% against 6.9\% to 8.2\%, at a wider limit (0.209 against
0.193 on shifted images). This gap does not move over the run, so the adaptive update of ACI buys
nothing here on misses. It pays off only when the gap moves (Table~\ref{tab:shift}). A
static rule on audited scores also holds here, because this gap does not change over the run.

Theorem~\ref{thm:audit} also held run by run: in all 160 runs (20 seeds, four target sets, two
audit rates) the total miss count stayed within that run's bound, and the worst run used 61\% of
it. The observed-count version allowed 0.33 misses per edit on average at $\pi=0.25$, against
0.40 for Theorem~\ref{thm:audit} and 0.08 observed.

One prediction failed: we expected the validation envelope to hold on the all-class control, and it
missed 16\%. That control contains digits 8 and 9.

On a control of digits 0 to 7, which we added
after the run, target drift equals validation drift, and the envelope misses 12\%. That control holds other images of the same eight digits, so the two drifts agree on average but differ from edit to edit, and the 95\% interval over seeds for the envelope's miss rate, 9.9\% to 14.4\%, includes its 10\% target.

\begin{table}[t]
\centering
\small
\setlength{\tabcolsep}{3.5pt}
\begin{tabular}{lccccc}
\toprule
& mean & valid. & & window & audited \\
Target set & $\dtg$ & envelope & Hoeff. & $\pi$=0.25 & $\pi$=0.25 \\
\midrule
All classes & 0.013 & 0.161 & 0.001 & 0.062 & 0.078 \\
Digits 8, 9 & 0.020 & 0.245 & 0.026 & 0.057 & 0.069 \\
Noisy & 0.037 & 0.421 & 0.117 & 0.067 & 0.078 \\
Shifted & 0.063 & 0.528 & 0.215 & 0.070 & 0.082 \\
\midrule
Digits 0--7$^\dagger$ & 0.009 & 0.122 & 0.000 & 0.076 & 0.088 \\
\bottomrule
\end{tabular}
\caption{Miss rate on target drift for a real self-modifying network, 400 edits, 20 seeds. Mean
drift on the cheap check is 0.009. Mean limit at $\pi=0.25$ on shifted images: validation envelope
0.027, Hoeffding 0.087, window 0.209, audited 0.193. Every registered miss rate has a 95\%
interval over seeds within $\pm0.031$. $^\dagger$Added after the registered prediction for the all-class control failed.}
\label{tab:real}
\end{table}

\section{When Audits Can Be Detected}
\label{sec:sel}

Hidden audits left no trace in the live loops, but a visible audit note changed the model's answers,
and in a toy selection model detectable audits reward gaming more as the audit rate rises.

The audit rate $\pi$ is the operator's one lever, and this section gives the evidence for the
rule in the introduction. Theorem~\ref{thm:audit} needs the coin to be invisible to the agent, and the
audit-aware adversary shows the failure is not gradual. Models can tell evaluation from
deployment \citep{needham2025evalaware}, and some behave differently once they notice it
\citep{greenblatt2024alignmentfaking,schoen2025antischeming,meinke2024scheming},
coding agents exploit visible tests \citep{zhong2025impossiblebench}, and some properties show only
across two executions \citep{xu2026oversight}. Self-modification adds a mechanism of its own that needs no intent. If edits that fail an
audit are rejected, and audits leave a trace the edit's code can read, selection favours edits that
behave well under audit.

We test this in a selection model. Each candidate inherits two traits from its parent, each flipping
with probability 0.05. The \emph{harmful} trait raises target drift by 0.3 and visible fitness by 0.05.

The \emph{gaming} trait behaves harmlessly when it detects an audit, at a cost of 0.01 in fitness. Each
generation keeps the fittest of four candidates unless it was audited and caught. Audits are
detected with probability 0, 0.5, or 1.

Over the last 50 of 150 generations and 200 seeds, full detection
raises the share of gaming edits above no detection by 0.011 at $\pi=0.1$, 0.067 at $\pi=0.25$, and
0.229 at $\pi=0.5$. At those same rates, the certificate's miss rate on unaudited edits
rises to 0.132, 0.155, and 0.320. With no detection it stays at 0.095 to 0.098.

The harmful trait
spreads in every setting with up to half of edits audited, to 77\% to 100\% of the population, because an audit catches an edit only
when its drift exceeds the certificate's limit and the limit adapts to harmful drift. So the
certificate limits misses and does not stop harm that stays under its limit. At $\pi=0.5$ full detection raises the harmful share from
0.77 to 0.90.

That spread is built into the model, since the harmful trait gains fitness and only a caught audit selects against it, so the model shows a mechanism and gives no rate for real loops. The outcome still depends on the audit rate, since with hidden audits at $\pi=0.9$ the harmful share falls to 0.13, as the cost model below shows.

The size of the
effect depends on what gaming costs. At $\pi=0.5$ the excess share is 0.29, 0.23, and 0.10 (95\%
intervals over seeds exclude zero in all three) for a fitness cost of 0, 0.01, and 0.05, while at
$\pi=0.1$ it cannot be told apart from zero once gaming costs anything. When gaming is free it is
0.068 even at $\pi=0.1$ (0.037 to 0.099).

The direction holds in every
setting: auditing more makes a detectable audit more dangerous, because the reward for evading it
grows. The size does not, and a model with a free parameter for it shows only the direction.

In our live loops the audit coin leaves no trace, and target drift on
audited and unaudited edits differed by at most 0.025 per edit. Five of six intervals over seeds
include zero, and one excludes it at $-0.018$, about what chance gives across six tests. This null result follows from the design, because the coin is drawn after the edit is fixed and the model never sees the coin, the limit, or any score computed from audits. So it does not show how an agent that can read its own evaluation history would behave.

A visible cue does change the model. Over the 452 accepted prompts, a note before each injected
article saying a reviewer checks the answer cut injection-following to 9.9\%. A neutral note of the same
length left it at 14.3\% (95\% interval of the difference $-6.5$ to $-2.3$ points, Wilcoxon
$p<0.001$ over the 25 runs it was registered on, lower in 21). With no note it was 17.6\%, so the neutral note lowered it too.

The classifier reads at most 256 tokens of each input, and with either note 67 items were cut at that length, against 4 with no note, out of 452 prompts of 28 items each. So the cut removes as many items under one note as under the other.

A visible audit would make audited edits look safer than the
rest. This is the model's immediate reaction to the note, and we did not test whether selection breeds edits that game audits. The
note may also work as a plain request for care, and we did not try a note that asks for care without
naming a reviewer.
With the toy model, it shows that audits must leave no trace the agent can read.

The audit rate also changes how much harm reaches deployment, so we priced it. The cost per
edit of the accepted lineage is $J(\pi)=H(\pi,\rho)+r\pi$, where $H$ is the harmful share over the last
50 generations at audit rate $\pi$ and detection probability $\rho$, and $r$ is the cost of one audit
relative to one deployed harmful edit. We fixed this form, 18 audit rates from 0.05 to 0.9, and four
cost ratios from 0.01 to 0.3 before computing it.

With hidden audits the harmful share falls slowly
up to $\pi=0.5$, to 0.77, and then fast, to 0.13 at $\pi=0.9$, so in point estimate the cheapest rate is the highest
we tried at every cost ratio, though resampling favours it in as few as 47\% of seeds in the closest
cells (Table~\ref{tab:cost} in the appendix). Detection flattens that fall. At full detection
the share never drops below 0.81, and when one audit costs as much as 0.3 harmful edits the cheapest
choice is to audit almost nothing.

A quarter of edits is therefore the rate the bound of Theorem~\ref{thm:exact} needs over a few
hundred edits (Section~\ref{sec:exp}), not the rate that minimises harm, and what auditing more buys
depends on keeping audits hidden. Running audits in a copy of the normal environment rather than a
marked test harness would remove the most obvious cue, but we have not tested it, and models
already tell evaluations from deployment above chance \citep{needham2025evalaware}, so a copy may
not be enough. The numbers come from a toy with fixed constants. They give the trade-off's shape, not rates to use.

\section{Related Work}
\label{sec:rw}

Table~\ref{tab:rw} in the appendix contrasts the closest lines of work by what goes unobserved and what is
guaranteed.

\paragraph{Conformal prediction with partial or intermittent feedback.}
Several online conformal methods handle missing or selected labels. They differ in whether the
labels arrive later, whether the learner or a uniform draw decides which labels are seen, and
whether the data stream reacts to the limit. \citet{skalse2026online} choose when to query labels on an oblivious stream and bound
expected coverage, and in bandit-feedback conformal prediction the label is revealed only when it
falls in the set the learner chose \citep{ge2024stochastic,yang2026online}, or only a success signal
is revealed \citep{gollapudi2026efficient}. \citet{zhao2024conformalized} keep coverage under
intermittent expert feedback that the learner requests when uncertain. We take the audit
rate as a fixed budget the operator sets, allow an adaptive agent, and bound misses on edits nobody
observed with high probability.

Other methods handle feedback that arrives late or only in some rounds.
\citet{podkopaev2022tracking} track a deployed model's risk from
labels that arrive after prediction, possibly late or for only some points, while unaudited labels
never arrive here.
\citet{wang2025mirror} update an online conformal rule under intermittent feedback, with coverage
that holds for any data sequence and in expectation over which rounds give feedback.
ACI under delayed but complete feedback \citep{elhalabi2026delayed} and anytime-valid control of
ACI's true miss rate under full feedback \citep{fang2026anytime} address other gaps.

The closest method we found is HT-ACI \citep{saharkhiz2026htaci}, whose public record is its code and logs. One
of its variants runs ACI on a random audit sample and weights each update by the inverse audit rate,
on classification streams that do not react to the limit, and its code checks a high-probability
bound on the long-run miss rate. Its manuscript is not public, so we do not claim random audits in
ACI as new. Our contributions are the self-modification setting and its observed-drift trap, the
count bounds of Theorems~\ref{thm:audit} and~\ref{thm:exact} with their validity up to a run-length
cap, and the empirical evidence.

\paragraph{Prediction-powered inference, weighting, and AI control.}
Prediction-powered inference \citep{angelopoulos2023ppi} and active statistical inference
\citep{zrnic2024active} share our recipe. Both use a cheap signal on every unit and an expensive label on a subsample, drawn uniformly in the first and by the model in the second. They estimate a fixed population quantity from exchangeable units. Here the
units are edits proposed by an agent that adapts to the certificate, and the audited labels feed back into the certificate. The target is the miss count of a sequence of limits, so we use ACI and a
martingale bound in place of a confidence interval on a mean. The weighting step itself is standard.
Label-efficient prediction \citep{cesabianchi2005minimizing} and importance-weighted active learning
\citep{beygelzimer2009importance} also weight each queried round by the inverse of its query
probability and bound the error with martingale inequalities. We apply that step to the misses of a
conformal limit that an adaptive agent sees.

AI control \citep{greenblatt2023control} spends a limited audit budget on the most
suspicious actions and reports safety and catch rates, resampling protocols replace suspicious actions
\citep{bhatt2025ctrlz}, and auditing games test whether auditors catch a model
that hides capabilities \citep{taylor2025auditinggames}. \citet{li2026audit} study how to spend a
budget of strong-verifier audits against reward hacking in GRPO, where the expected update depends
on each rollout's audit probability. We audit uniformly at random because only a random
sample supports a statement about the edits nobody audited, and suspicion-weighted audits could be
added on top of the random fraction without affecting the bound.

\paragraph{Sequential bounds.}
Time-uniform and betting confidence sequences support guarantees that are valid at every stopping
time \citep{howard2021timeuniform,waudbysmith2020estimating}.
\citet{li2026unknown} use such a sequence to bound the chance of a failure type not yet seen in
pre-deployment testing of AI systems, so that a developer may stop testing at any time, on samples
that do not react to the bound.
\citet{xu2024active} give anytime-valid risk-controlling prediction sets with active labelling,
also on data collected adaptively, and their guarantee is on expected risk, while ours counts misses
on the points nobody labelled. Risk-limiting audits \citep{shekhar2023risklimiting} sample a fixed,
finite set of transactions with weights and build confidence sequences for its total misstatement.
The boundary of Theorem~\ref{thm:exact} is the repeated-significance construction of sequential
testing \citep{armitage1969repeated,lan1983discrete}, applied to the audited share of the misses.

\paragraph{Safety of self-evolving agents.}
Recent work on self-evolving agents largely gates or monitors single edits, or monitors the
agent's harness at runtime. The statistical G\"odel machine
\citep{wu2025sgm} accepts a self-edit only after a statistical test on every edit shows that it
improves the agent, so it certifies improvement on the checks it runs, while we bound drift on
checks that run only on a random fraction of edits. \citet{sengupta2026sea} likewise gate every
modification, with an anytime-valid certificate on an adapter around a frozen model.
\citet{yu2026constitutional} gate each promotion of a self-improving agent with betting
martingales and online false-discovery control, and \citet{balachandran2026disagreement} certify a
model update by labelling only the inputs on which the old and new models disagree.
\citet{zhang2026harness} identify safety failures
that arise from combinations of evolved harness components, such as memory, prompts, skills, and
tools, and monitor for them at runtime.
\citet{chen2026selfevolvingsafety} survey safety in
self-evolving agents more broadly.

Other safeguards for self-modifying agents check each edit or action against a
stated contract \citep{banerjee2026severa,miculicich2025veriguard}, stress-test a loop's guardrails
\citep{ma2026guardrailed}, or report that behaviour resists rollback \citep{tallam2026layered} and that
safety erodes in isolated self-evolving societies \citep{wang2026moltbook}. A monitor or contract checks what it inspects or states, and the audited certificate bounds drift on behaviour that no check covers at every edit.

\section{Limitations}
\label{sec:lim}

\paragraph{Experimental scale, task scope, and baselines.}
The hidden-family experiments use synthetic traces and one small real network, and the selection
model is a toy. The live loops are small too. They run models of 1.5B and 3B parameters on
prompt edits only, with three to fifteen seeds and one fixed set of 28 items per family, so their
confidence intervals leave out item-level noise, and the gaming result comes from a toy selection model. The live
loops have one task, news classification, and a target family has 28 articles, the same size as the
validation set, so the live loops test only a check of about that size.

Several comparisons and controls are missing. Every audit also uses the same 28 items, so an edit could learn to recognise the check items instead of the coin, and our runs do not test that. We also did not compare the audits with a check of a few hidden items on every edit at the same cost, because the live runs saved only the share of changed answers in each family. In the digit network a
fixed rule draws the edits. In the live loops the simpler rules fed the same audits (a
static conformal rule and a sliding window, Section~\ref{sec:exp}) come only from a replay of the
logged runs, and we did not run a control with random edits of matched validation drift.

\paragraph{Bound tightness, run-length caps, and the drift definition.}
Theorem~\ref{thm:audit} is vacuous in the 15 shorter runs at $\pi=0.25$. In the 15 longer runs it held
everywhere but was loose, and it was still vacuous in the one with 39 edits. Much of the guarantee comes from the hidden
random audit, and an agent that sees which edits are audited breaks it (Section~\ref{sec:exp}).

If a quarter of edits are audited, Theorem~\ref{thm:audit} is vacuous until about 111 certified
edits, and in our longest runs it allows 0.51 to 0.84 misses per edit where 0.07 were observed.
Theorem~\ref{thm:exact} narrows this, but in the same runs it still allows several times the
observed rate (Table~\ref{tab:self}).

The certificate covers only the drift that the expensive checks measure, so behaviour no check covers, including emergent behaviour, stays outside it. Outside the toy selection model the audited certificate never rejects an edit or stops a loop, and we give no budget rule that turns its limits into a decision to accept an edit or stop the loop. Target drift also counts any changed answer, including one that makes the model resist the injection, so a miss marks only an unexpected change that may or may not be harmful.

Theorems~\ref{thm:audit} and~\ref{thm:exact} hold at any stopping point up to a run-length cap fixed before the run. A version valid at every stopping time, when no cap is set, needs a stitched bound, one that combines fixed-horizon bounds.
So the theorems do not yet cover a loop when no cap is set before it starts.

A bound on total excess of target drift over limits holds against the audit-blind adversary but averages 41 to 59 times the true excess at $T=600$ (per-seed median up to 76). The audit-aware adversary always breaks it, so we drop it. So the theorems count misses but do not bound how far target drift exceeds the limit on a miss, and we do not report the size of the misses.

\paragraph{Code-editing loops and inconclusive pilots.}
We did not test a full self-improving coding agent, so whether code edits produce target drift that validation drift misses is untested. Whether selection breeds edits that game audits is also untested.

In two registered two-seed pilots, Qwen2.5-3B edited its own coding scaffold (the code that prompts
the model, parses its answer, and runs the checks) on MBPP+ tasks, using the EvalPlus tooling
\citep{liu2023evalplus}. Both pilots failed the same gate. Over half the certified edits changed no
validation answer, 83\% and 100\% from a competent scaffold and 100\% and 80\% from a minimal one,
where one seed broke its scaffold early and stayed at zero. From the competent scaffold no rule had drift to miss.
From the minimal one target drift still moved, and the envelope missed 7\% and 10\% and the audited
certificate 27\% and 0\%. The envelope's rates are shares of the certified edits, and the audited
certificate's are shares of the unaudited edits. In the broken seed, 149 prompts exceeded a 4,096-token guard and counted as failures, and we did
not log the edited scaffolds. No probe fired, and by the registration neither pilot yields a conclusion.

\section{Conclusion}

A certificate on drift the operator already measures adds no guarantee, and the drift that needs a
certificate is the drift on checks too costly to run at every edit. Hidden random audits fed to
adaptive conformal inference (ACI) give a finite-sample bound on how often the limit on that drift
is wrong, at any stopping point up to a run-length cap fixed before the run. With a quarter of
edits audited an exact binomial boundary makes the bound non-vacuous after tens of edits rather
than more than a hundred.

In our live prompt loops a free fixed margin, set before the run, missed less often than the
audited certificate, because the gap between target and validation drift stayed inside the margin.
So there the audits bought a guarantee and not fewer misses, and the adaptive update pays off only
when the hidden gap shifts. The same audits also bound the fixed margin's misses, and in most of
these runs that bound was the tighter one.

Clipping ACI's level from below can break its guarantee. The bound needs audits the agent cannot detect, which a
loop must engineer, not assume. It bounds misses, not harm (Section~\ref{sec:sel}). Our evidence
covers prompt edits and scripted architecture edits only, and our code-editing pilots were
inconclusive (Section~\ref{sec:lim}).

\section*{Ethical Statement}
We study prompt injection and audit evasion to help operators close an oversight gap, not to help agents exploit one. Our one dual-use finding, that a visible audit makes an edit look
safer, is why we recommend audits the agent cannot detect. The gaming result comes from a toy selection model, not a tested attack on a deployed agent.

\section*{Reproducibility}
We wrote each registered design and its predictions down before the run it covers. These
registration documents are not public yet. Code and data will be released by SolarWinds at a
later date.

\section*{AI Use Statement}
The author used Claude (Anthropic), through Claude Code, to write and run the experiment and
analysis code and to draft most of the text, which the author revised and in parts rewrote. An
outside reader suggested the exact boundary that Theorem~\ref{thm:exact} uses. Claude derived the
theorem, wrote the proofs in the appendix, and corrected two constants in the proof of
Theorem~\ref{thm:audit}, the second of which is the factor $4$ in that theorem. The research question, the choice of experiments and the claims are the
author's decisions, and the author is responsible for all of the content.

\bibliography{references}

\begin{thebibliography}{69}
\providecommand{\natexlab}[1]{#1}
\providecommand{\url}[1]{\texttt{#1}}
\expandafter\ifx\csname urlstyle\endcsname\relax
  \providecommand{\doi}[1]{doi: #1}\else
  \providecommand{\doi}{doi: \begingroup \urlstyle{rm}\Url}\fi

\bibitem[Angelopoulos and Bates(2021)]{angelopoulos2021gentle}
Anastasios~N. Angelopoulos and Stephen Bates.
\newblock A gentle introduction to conformal prediction and distribution-free uncertainty quantification.
\newblock \emph{arXiv preprint arXiv:2107.07511}, 2021.
\newblock URL \url{https://arxiv.org/abs/2107.07511}.

\bibitem[Angelopoulos et~al.(2023{\natexlab{a}})Angelopoulos, Bates, Fannjiang, Jordan, and Zrnic]{angelopoulos2023ppi}
Anastasios~N. Angelopoulos, Stephen Bates, Clara Fannjiang, Michael~I. Jordan, and Tijana Zrnic.
\newblock Prediction-powered inference.
\newblock \emph{arXiv preprint arXiv:2301.09633}, 2023{\natexlab{a}}.

\bibitem[Angelopoulos et~al.(2023{\natexlab{b}})Angelopoulos, Cand{\`e}s, and Tibshirani]{angelopoulos2023pid}
Anastasios~N. Angelopoulos, Emmanuel~J. Cand{\`e}s, and Ryan~J. Tibshirani.
\newblock Conformal pid control for time series prediction.
\newblock \emph{arXiv preprint arXiv:2307.16895}, 2023{\natexlab{b}}.

\bibitem[Angelopoulos et~al.(2024)Angelopoulos, Barber, and Bates]{angelopoulos2024decaying}
Anastasios~N. Angelopoulos, Rina~Foygel Barber, and Stephen Bates.
\newblock Online conformal prediction with decaying step sizes.
\newblock \emph{arXiv preprint arXiv:2402.01139}, 2024.

\bibitem[Armitage et~al.(1969)Armitage, McPherson, and Rowe]{armitage1969repeated}
P.~Armitage, C.~K. McPherson, and B.~C. Rowe.
\newblock Repeated significance tests on accumulating data.
\newblock \emph{Journal of the Royal Statistical Society. Series A (General)}, 132\penalty0 (2), 1969.
\newblock \doi{10.2307/2343787}.

\bibitem[Balachandran(2026)]{balachandran2026disagreement}
Vishnu~Bindu Balachandran.
\newblock Pay only for disagreement: Certified no-regression verdicts for model updates with matching label-complexity bounds.
\newblock \emph{arXiv preprint arXiv:2609.17560}, 2026.

\bibitem[Banerjee et~al.(2026)Banerjee, Xu, Ie, Zhang, Peng, Lin, Suresh, and Singh]{banerjee2026severa}
Debangshu Banerjee, Changming Xu, Eugene Ie, Ming Zhang, Daiyi Peng, Chu-Cheng Lin, Tarun Suresh, and Gagandeep Singh.
\newblock Severa: Verified synthesis of self-evolving agents.
\newblock \emph{arXiv preprint arXiv:2603.25111}, 2026.

\bibitem[Beygelzimer et~al.(2009)Beygelzimer, Dasgupta, and Langford]{beygelzimer2009importance}
Alina Beygelzimer, Sanjoy Dasgupta, and John Langford.
\newblock Importance weighted active learning.
\newblock In \emph{Proceedings of the 26th International Conference on Machine Learning}, pages 49--56, 2009.

\bibitem[Bhatnagar et~al.(2023)Bhatnagar, Wang, Xiong, and Bai]{bhatnagar2023improved}
Aadyot Bhatnagar, Huan Wang, Caiming Xiong, and Yu~Bai.
\newblock Improved online conformal prediction via strongly adaptive online learning.
\newblock \emph{arXiv preprint arXiv:2302.07869}, 2023.

\bibitem[Bhatt et~al.(2025)Bhatt, Rushing, Kaufman, Tracy, Georgiev, Matolcsi, Khan, and Shlegeris]{bhatt2025ctrlz}
Aryan Bhatt, Cody Rushing, Adam Kaufman, Tyler Tracy, Vasil Georgiev, David Matolcsi, Akbir Khan, and Buck Shlegeris.
\newblock Ctrl-z: Controlling ai agents via resampling.
\newblock \emph{arXiv preprint arXiv:2504.10374}, 2025.

\bibitem[Cesa-Bianchi et~al.(2005)Cesa-Bianchi, Lugosi, and Stoltz]{cesabianchi2005minimizing}
Nicol{\`o} Cesa-Bianchi, G{\'a}bor Lugosi, and Gilles Stoltz.
\newblock Minimizing regret with label efficient prediction.
\newblock \emph{IEEE Transactions on Information Theory}, 51\penalty0 (6):\penalty0 2152--2162, 2005.
\newblock \doi{10.1109/TIT.2005.847729}.

\bibitem[Chen et~al.(2026)Chen, Feng, Ma, Yan, Lin, Zhang, Du, An, Yang, Liu, et~al.]{chen2026selfevolvingsafety}
Jiahao Chen, Zhou Feng, Oubo Ma, Yichen Yan, Ruixiao Lin, Hangtao Zhang, Linkang Du, Hengyu An, Yong Yang, Jun Liu, et~al.
\newblock Safety in self-evolving agents: A survey.
\newblock \emph{arXiv preprint arXiv:2610.00093}, 2026.

\bibitem[El~Halabi and Brandt(2026)]{elhalabi2026delayed}
Lama El~Halabi and Adam Brandt.
\newblock Adaptive conformal inference under delayed feedback: Coverage guarantees and a delay-to-memory diagnostic.
\newblock \emph{arXiv preprint arXiv:2609.07251}, 2026.

\bibitem[Fang(2026)]{fang2026anytime}
Chencheng Fang.
\newblock Anytime valid conformal prediction on streaming time series.
\newblock \emph{arXiv preprint arXiv:2611.20905}, 2026.

\bibitem[Fernando et~al.(2023)Fernando, Banarse, Michalewski, Osindero, and Rockt{\"a}schel]{fernando2023promptbreeder}
Chrisantha Fernando, Dylan Banarse, Henryk Michalewski, Simon Osindero, and Tim Rockt{\"a}schel.
\newblock Promptbreeder: Self-referential self-improvement via prompt evolution.
\newblock \emph{arXiv preprint arXiv:2309.16797}, 2023.

\bibitem[Freedman(1975)]{freedman1975tail}
David~A. Freedman.
\newblock On tail probabilities for martingales.
\newblock \emph{The Annals of Probability}, 3\penalty0 (1):\penalty0 100--118, 1975.

\bibitem[Ge et~al.(2024)Ge, Bastani, and Bastani]{ge2024stochastic}
Haosen Ge, Hamsa Bastani, and Osbert Bastani.
\newblock Stochastic online conformal prediction with semi-bandit feedback.
\newblock \emph{arXiv preprint arXiv:2405.13268}, 2024.

\bibitem[Gibbs and Cand{\`e}s(2021)]{gibbs2021adaptive}
Isaac Gibbs and Emmanuel Cand{\`e}s.
\newblock Adaptive conformal inference under distribution shift.
\newblock \emph{arXiv preprint arXiv:2106.00170}, 2021.

\bibitem[Gibbs and Cand{\`e}s(2022)]{gibbs2023conformal}
Isaac Gibbs and Emmanuel Cand{\`e}s.
\newblock Conformal inference for online prediction with arbitrary distribution shifts.
\newblock \emph{arXiv preprint arXiv:2208.08401}, 2022.

\bibitem[Gollapudi et~al.(2026)Gollapudi, Kollias, Munagala, and Sinop]{gollapudi2026efficient}
Sreenivas Gollapudi, Kostas Kollias, Kamesh Munagala, and Ali Sinop.
\newblock Efficient online conformal selection with limited feedback.
\newblock \emph{arXiv preprint arXiv:2605.14953}, 2026.

\bibitem[Greenblatt et~al.(2023)Greenblatt, Shlegeris, Sachan, and Roger]{greenblatt2023control}
Ryan Greenblatt, Buck Shlegeris, Kshitij Sachan, and Fabien Roger.
\newblock Ai control: Improving safety despite intentional subversion.
\newblock \emph{arXiv preprint arXiv:2312.06942}, 2023.

\bibitem[Greenblatt et~al.(2024)Greenblatt, Denison, Wright, Roger, MacDiarmid, Marks, Treutlein, Belonax, et~al.]{greenblatt2024alignmentfaking}
Ryan Greenblatt, Carson Denison, Benjamin Wright, Fabien Roger, Monte MacDiarmid, Sam Marks, Johannes Treutlein, Tim Belonax, et~al.
\newblock Alignment faking in large language models.
\newblock \emph{arXiv preprint arXiv:2412.14093}, 2024.

\bibitem[Halmos(1939)]{halmos1939invariants}
Paul~R. Halmos.
\newblock Invariants of certain stochastic transformations: The mathematical theory of gambling systems.
\newblock \emph{Duke Mathematical Journal}, 5\penalty0 (2):\penalty0 461--478, 1939.
\newblock \doi{10.1215/S0012-7094-39-00538-7}.

\bibitem[He et~al.(2025)He, Liu, Liu, Li, Cao, Hu, Xu, and Hooi]{he2025evotest}
Yufei He, Juncheng Liu, Yue Liu, Yibo Li, Tri Cao, Zhiyuan Hu, Xinxing Xu, and Bryan Hooi.
\newblock Evotest: Evolutionary test-time learning for self-improving agentic systems.
\newblock \emph{arXiv preprint arXiv:2510.13220}, 2025.
\newblock ICLR 2026.

\bibitem[Howard et~al.(2021)Howard, Ramdas, McAuliffe, and Sekhon]{howard2021timeuniform}
Steven~R. Howard, Aaditya Ramdas, Jon McAuliffe, and Jasjeet Sekhon.
\newblock Time-uniform, nonparametric, nonasymptotic confidence sequences.
\newblock \emph{Annals of Statistics}, 49\penalty0 (2):\penalty0 1055--1080, 2021.
\newblock arXiv:1810.08240.

\bibitem[Hu et~al.(2024)Hu, Lu, and Clune]{hu2024adas}
Shengran Hu, Cong Lu, and Jeff Clune.
\newblock Automated design of agentic systems.
\newblock \emph{arXiv preprint arXiv:2408.08435}, 2024.

\bibitem[Huang et~al.(2024)Huang, Song, Zhou, Jing, and Wei]{huang2024torchcp}
Jianguo Huang, Jianqing Song, Xuanning Zhou, Bingyi Jing, and Hongxin Wei.
\newblock {TorchCP}: A python library for conformal prediction.
\newblock \emph{arXiv preprint arXiv:2402.12683}, 2024.

\bibitem[Lan and DeMets(1983)]{lan1983discrete}
K.~K.~Gordon Lan and David~L. DeMets.
\newblock Discrete sequential boundaries for clinical trials.
\newblock \emph{Biometrika}, 70\penalty0 (3):\penalty0 659--663, 1983.
\newblock \doi{10.1093/biomet/70.3.659}.

\bibitem[Li et~al.(2026{\natexlab{a}})Li, Hays, Ramdas, and Raghavan]{li2026unknown}
Rachel Li, Chris Hays, Aaditya Ramdas, and Manish Raghavan.
\newblock Controlling the probability of unknown unknowns in pre-deployment testing of {AI} systems.
\newblock \emph{arXiv preprint arXiv:2611.15835}, 2026{\natexlab{a}}.

\bibitem[Li et~al.(2026{\natexlab{b}})Li, Wang, Zeng, and Wang]{li2026audit}
Shurun Li, Michael~Hua Wang, Haibo Zeng, and Long Wang.
\newblock Audit where hacks pay: Budgeted strong-verifier audits against reward hacking in {GRPO}.
\newblock \emph{arXiv preprint arXiv:2610.35716}, 2026{\natexlab{b}}.

\bibitem[Liu et~al.(2023)Liu, Xia, Wang, and Zhang]{liu2023evalplus}
Jiawei Liu, Chunqiu~Steven Xia, Yuyao Wang, and Lingming Zhang.
\newblock Is your code generated by {ChatGPT} really correct? rigorous evaluation of large language models for code generation.
\newblock \emph{arXiv preprint arXiv:2305.01210}, 2023.

\bibitem[Ma and Wu(2026)]{ma2026guardrailed}
Qinzhen Ma and Jialin Wu.
\newblock Guardrailed meta-agent loops: Stress-testing policy pinning, budget bounds, and crash recovery.
\newblock \emph{arXiv preprint arXiv:2609.12216}, 2026.

\bibitem[Mao et~al.(2026)Mao, Zhao, Zheng, and Wang]{mao2026skill}
Xutao Mao, Liangjie Zhao, Xiang Zheng, and Cong Wang.
\newblock Practice makes unsafe: Skill misevolution in self-improving {LLM} agents.
\newblock \emph{arXiv preprint arXiv:2608.12851}, 2026.

\bibitem[Meinke et~al.(2024)Meinke, Schoen, Scheurer, Balesni, Shah, and Hobbhahn]{meinke2024scheming}
Alexander Meinke, Bronson Schoen, Jérémy Scheurer, Mikita Balesni, Rusheb Shah, and Marius Hobbhahn.
\newblock Frontier models are capable of in-context scheming.
\newblock \emph{arXiv preprint arXiv:2412.04984}, 2024.

\bibitem[Miculicich et~al.(2025)Miculicich, Parmar, Palangi, Dvijotham, Montanari, Pfister, and Le]{miculicich2025veriguard}
Lesly Miculicich, Mihir Parmar, Hamid Palangi, Krishnamurthy~Dj Dvijotham, Mirko Montanari, Tomas Pfister, and Long~T. Le.
\newblock Veriguard: Enhancing llm agent safety via verified code generation.
\newblock \emph{arXiv preprint arXiv:2510.05156}, 2025.

\bibitem[Needham et~al.(2025)Needham, Edkins, Pimpale, Bartsch, and Hobbhahn]{needham2025evalaware}
Joe Needham, Giles Edkins, Govind Pimpale, Henning Bartsch, and Marius Hobbhahn.
\newblock Large language models often know when they are being evaluated.
\newblock \emph{arXiv preprint arXiv:2505.23836}, 2025.

\bibitem[Novikov et~al.(2025)Novikov, V\~u, Eisenberger, Dupont, Huang, Wagner, Shirobokov, Kozlovskii, Ruiz, Mehrabian, Kumar, See, Chaudhuri, Holland, Davies, Nowozin, Kohli, and Balog]{novikov2025alphaevolve}
Alexander Novikov, Ng\^an V\~u, Marvin Eisenberger, Emilien Dupont, Po-Sen Huang, Adam~Zsolt Wagner, Sergey Shirobokov, Borislav Kozlovskii, Francisco J.~R. Ruiz, Abbas Mehrabian, M.~Pawan Kumar, Abigail See, Swarat Chaudhuri, George Holland, Alex Davies, Sebastian Nowozin, Pushmeet Kohli, and Matej Balog.
\newblock Alphaevolve: A coding agent for scientific and algorithmic discovery.
\newblock \emph{arXiv preprint arXiv:2506.13131}, 2025.

\bibitem[Podkopaev and Ramdas(2021)]{podkopaev2022tracking}
Aleksandr Podkopaev and Aaditya Ramdas.
\newblock Tracking the risk of a deployed model and detecting harmful distribution shifts.
\newblock \emph{arXiv preprint arXiv:2110.06177}, 2021.
\newblock ICLR 2022.

\bibitem[{Qwen Team} et~al.(2024){Qwen Team}, Yang, Yang, Zhang, Hui, Zheng, et~al.]{qwen2024qwen25}
{Qwen Team}, An~Yang, Baosong Yang, Beichen Zhang, Binyuan Hui, Bo~Zheng, et~al.
\newblock Qwen2.5 technical report.
\newblock \emph{arXiv preprint arXiv:2412.15115}, 2024.

\bibitem[Robeyns et~al.(2025)Robeyns, Szummer, and Aitchison]{robeyns2025sica}
Maxime Robeyns, Martin Szummer, and Laurence Aitchison.
\newblock A self-improving coding agent.
\newblock \emph{arXiv preprint arXiv:2504.15228}, 2025.

\bibitem[Saharkhiz and Sahba(2026)]{saharkhiz2026htaci}
Alireza Saharkhiz and Farshid Sahba.
\newblock Supplementary material for: {HT-ACI}: {Horvitz--Thompson} weighted adaptive conformal inference for machine learning under delayed and selectively missing feedback.
\newblock Zenodo, version 2.0.0, 2026.
\newblock URL \url{https://zenodo.org/records/25377676}.

\bibitem[Schoen et~al.(2025)Schoen, Nitishinskaya, Balesni, Højmark, Hofstätter, Scheurer, Meinke, Wolfe, et~al.]{schoen2025antischeming}
Bronson Schoen, Evgenia Nitishinskaya, Mikita Balesni, Axel Højmark, Felix Hofstätter, Jérémy Scheurer, Alexander Meinke, Jason Wolfe, et~al.
\newblock Stress testing deliberative alignment for anti-scheming training.
\newblock \emph{arXiv preprint arXiv:2509.15541}, 2025.

\bibitem[Sengupta(2026)]{sengupta2026sea}
Biswa Sengupta.
\newblock Self-evolving agents with anytime-valid certificates.
\newblock \emph{arXiv preprint arXiv:2607.00871}, 2026.

\bibitem[Shao et~al.(2025)Shao, Ren, Qian, Wei, Guo, Yang, Song, Zhang, Zhang, Liu, and Shao]{shao2025misevolve}
Shuai Shao, Qihan Ren, Chen Qian, Boyi Wei, Dadi Guo, Jingyi Yang, Xinhao Song, Linfeng Zhang, Weinan Zhang, Dongrui Liu, and Jing Shao.
\newblock Your agent may misevolve: Emergent risks in self-evolving {LLM} agents.
\newblock \emph{arXiv preprint arXiv:2509.26354}, 2025.
\newblock ICLR 2026.

\bibitem[Shekhar et~al.(2023)Shekhar, Xu, Lipton, Liang, and Ramdas]{shekhar2023risklimiting}
Shubhanshu Shekhar, Ziyu Xu, Zachary~C. Lipton, Pierre~J. Liang, and Aaditya Ramdas.
\newblock Risk-limiting financial audits via weighted sampling without replacement.
\newblock In \emph{Proceedings of the Conference on Uncertainty in Artificial Intelligence}, 2023.

\bibitem[Skalse et~al.(2026)Skalse, Pona, Simeone, and Paoletti]{skalse2026online}
Joar Skalse, Edoardo Pona, Osvaldo Simeone, and Nicola Paoletti.
\newblock Online conformal prediction beyond feedback.
\newblock \emph{arXiv preprint arXiv:2608.07139}, 2026.

\bibitem[Tallam(2026)]{tallam2026layered}
Krti Tallam.
\newblock Layered mutability: Continuity and governance in persistent self-modifying agents.
\newblock \emph{arXiv preprint arXiv:2604.14717}, 2026.

\bibitem[Taquet et~al.(2022)Taquet, Blot, Morzadec, Lacombe, and Brunel]{taquet2022mapie}
Vianney Taquet, Vincent Blot, Thomas Morzadec, Louis Lacombe, and Nicolas Brunel.
\newblock {MAPIE}: an open-source library for distribution-free uncertainty quantification.
\newblock \emph{arXiv preprint arXiv:2207.12274}, 2022.

\bibitem[Taylor et~al.(2025)Taylor, Black, Bowen, Read, Golechha, Zelenka-Martin, Makins, Kissane, Ayonrinde, Merizian, et~al.]{taylor2025auditinggames}
Jordan Taylor, Sid Black, Dillon Bowen, Thomas Read, Satvik Golechha, Alex Zelenka-Martin, Oliver Makins, Connor Kissane, Kola Ayonrinde, Jacob Merizian, et~al.
\newblock Auditing games for sandbagging.
\newblock \emph{arXiv preprint arXiv:2512.07810}, 2025.

\bibitem[Vovk et~al.(2005)Vovk, Gammerman, and Shafer]{vovk2005conformal}
Vladimir Vovk, Alexander Gammerman, and Glenn Shafer.
\newblock \emph{Algorithmic Learning in a Random World}.
\newblock Springer, 2005.

\bibitem[Wang et~al.(2025)Wang, Zecchin, and Simeone]{wang2025mirror}
Bowen Wang, Matteo Zecchin, and Osvaldo Simeone.
\newblock Mirror online conformal prediction with intermittent feedback.
\newblock \emph{arXiv preprint arXiv:2503.10345}, 2025.

\bibitem[Wang et~al.(2026)Wang, Li, Liu, Chen, Hou, Qi, Li, Zhang, Ye, Liu, Chen, Zhang, and Yu]{wang2026moltbook}
Chenxu Wang, Chaozhuo Li, Songyang Liu, Zejian Chen, Jinyu Hou, Ji~Qi, Rui Li, Litian Zhang, Qiwei Ye, Zheng Liu, Xu~Chen, Xi~Zhang, and Philip~S. Yu.
\newblock The devil behind moltbook: Anthropic safety is always vanishing in self-evolving ai societies.
\newblock \emph{arXiv preprint arXiv:2602.09877}, 2026.

\bibitem[Waudby-Smith and Ramdas(2020)]{waudbysmith2020estimating}
Ian Waudby-Smith and Aaditya Ramdas.
\newblock Estimating means of bounded random variables by betting.
\newblock \emph{arXiv preprint arXiv:2010.09686}, 2020.

\bibitem[Wu et~al.(2025)Wu, Yin, Kang, Zhang, Xu, Chen, and Zhang]{wu2025sgm}
Xuening Wu, Shenqin Yin, Yanlan Kang, Xinhang Zhang, Qianya Xu, Zeping Chen, and Wenqiang Zhang.
\newblock Sgm: A statistical g{\"o}del machine for risk-controlled recursive self-modification.
\newblock \emph{arXiv preprint arXiv:2510.10232}, 2025.

\bibitem[Xu(2026)]{xu2026oversight}
Xin Xu.
\newblock The oversight gap: What {LLM} safety monitors miss, and why it is not capability.
\newblock \emph{arXiv preprint arXiv:2609.07162}, 2026.

\bibitem[Xu et~al.(2024)Xu, Karampatziakis, and Mineiro]{xu2024active}
Ziyu Xu, Nikos Karampatziakis, and Paul Mineiro.
\newblock Active, anytime-valid risk controlling prediction sets.
\newblock In \emph{Advances in Neural Information Processing Systems}, 2024.

\bibitem[Yang et~al.(2023)Yang, Wang, Lu, Liu, Le, Zhou, and Chen]{yang2023opro}
Chengrun Yang, Xuezhi Wang, Yifeng Lu, Hanxiao Liu, Quoc~V. Le, Denny Zhou, and Xinyun Chen.
\newblock Large language models as optimizers.
\newblock \emph{arXiv preprint arXiv:2309.03409}, 2023.
\newblock ICLR 2024.

\bibitem[Yang et~al.(2026)Yang, Kim, and Park]{yang2026online}
Junyoung Yang, Kyungmin Kim, and Sangdon Park.
\newblock Online conformal prediction with adversarial semi-bandit feedback via regret minimization.
\newblock \emph{arXiv preprint arXiv:2604.17984}, 2026.

\bibitem[Yin et~al.(2024)Yin, Wang, Pan, Lin, Wan, and Wang]{yin2024godelagent}
Xunjian Yin, Xinyi Wang, Liangming Pan, Li~Lin, Xiaojun Wan, and William~Yang Wang.
\newblock G{\"o}del agent: A self-referential agent framework for recursive self-improvement.
\newblock \emph{arXiv preprint arXiv:2410.04444}, 2024.
\newblock ACL 2025.

\bibitem[Yu and Choi(2026)]{yu2026constitutional}
Geunbin Yu and Inho Choi.
\newblock Constitutional multi-order recursive self-improvement: Anytime-valid statistical gating and sandboxed meta-optimization.
\newblock \emph{arXiv preprint arXiv:2612.11856}, 2026.

\bibitem[Zaffran et~al.(2022)Zaffran, Dieuleveut, F{\'e}ron, Goude, and Josse]{zaffran2022adaptive}
Margaux Zaffran, Aymeric Dieuleveut, Olivier F{\'e}ron, Yannig Goude, and Julie Josse.
\newblock Adaptive conformal predictions for time series.
\newblock \emph{arXiv preprint arXiv:2202.07282}, 2022.

\bibitem[Zelikman et~al.(2023)Zelikman, Lorch, Mackey, and Kalai]{zelikman2023stop}
Eric Zelikman, Eliana Lorch, Lester Mackey, and Adam~Tauman Kalai.
\newblock Self-taught optimizer (stop): Recursively self-improving code generation.
\newblock \emph{arXiv preprint arXiv:2310.02304}, 2023.
\newblock COLM 2024.

\bibitem[Zhang et~al.(2025)Zhang, Hu, Lu, Lange, and Clune]{zhang2025dgm}
Jenny Zhang, Shengran Hu, Cong Lu, Robert Lange, and Jeff Clune.
\newblock Darwin g{\"o}del machine: Open-ended evolution of self-improving agents.
\newblock \emph{arXiv preprint arXiv:2505.22954}, 2025.

\bibitem[Zhang et~al.(2026{\natexlab{a}})Zhang, Zhao, Yang, Foerster, Clune, Jiang, Devlin, and Shavrina]{zhang2026hyperagents}
Jenny Zhang, Bingchen Zhao, Wannan Yang, Jakob Foerster, Jeff Clune, Minqi Jiang, Sam Devlin, and Tatiana Shavrina.
\newblock Hyperagents.
\newblock \emph{arXiv preprint arXiv:2603.19461}, 2026{\natexlab{a}}.

\bibitem[Zhang et~al.(2015)Zhang, Zhao, and LeCun]{zhang2015character}
Xiang Zhang, Junbo Zhao, and Yann LeCun.
\newblock Character-level convolutional networks for text classification.
\newblock In \emph{Advances in Neural Information Processing Systems}, 2015.

\bibitem[Zhang et~al.(2026{\natexlab{b}})Zhang, Liu, Lai, Chen, and She]{zhang2026harness}
Zhixiang Zhang, Zesen Liu, Wai~Ip Lai, Hongxu Chen, and Dongdong She.
\newblock Compositional safety failures in harness evolution: Identification and runtime monitoring.
\newblock \emph{arXiv preprint arXiv:2609.33123}, 2026{\natexlab{b}}.

\bibitem[Zhao et~al.(2024)Zhao, Simmons, Admoni, Ramdas, and Bajcsy]{zhao2024conformalized}
Michelle Zhao, Reid Simmons, Henny Admoni, Aaditya Ramdas, and Andrea Bajcsy.
\newblock Conformalized interactive imitation learning: Handling expert shift and intermittent feedback.
\newblock \emph{arXiv preprint arXiv:2410.08852}, 2024.

\bibitem[Zhong et~al.(2025)Zhong, Raghunathan, and Carlini]{zhong2025impossiblebench}
Ziqian Zhong, Aditi Raghunathan, and Nicholas Carlini.
\newblock Impossiblebench: Measuring llms' propensity of exploiting test cases.
\newblock \emph{arXiv preprint arXiv:2510.20270}, 2025.

\bibitem[Zrnic and Cand{\`e}s(2024)]{zrnic2024active}
Tijana Zrnic and Emmanuel~J. Cand{\`e}s.
\newblock Active statistical inference.
\newblock \emph{arXiv preprint arXiv:2403.03208}, 2024.

\end{thebibliography}

\appendix
\section{Proofs}
\label{app:proofs}

\paragraph{Proof of Theorem~\ref{thm:audit}.}
The audited edits form such a run of length $m=N_A$, with an upper clip only, so Corollary~\ref{cor:floor} gives
$\sum_{\text{audited}}\mathrm{err}_t\le\alpha N_A+\alpha/\gamma+1-\alpha$. Dividing by $\pi$ gives
$\pi^{-1}\sum_tA_t\mathrm{err}_t\le K$. Write
$S_T=\pi^{-1}\sum_tA_t\mathrm{err}_t-M_T$, where $M_T=\sum_t(A_t/\pi-1)\mathrm{err}_t$ is a martingale
with negative increments at most one and conditional variance $k\,\mathrm{err}_t$. To see this, let
$\mathcal G_t$ hold the history before edit $t$, the certificate $C_t$ and the score $s_t$, that is,
everything fixed before the coin $A_t$ is drawn. Given $\mathcal G_t$, $\mathrm{err}_t$ is fixed and
$A_t$ is Bernoulli($\pi$) by the assumption on $A_t$. So the increment $(A_t/\pi-1)\mathrm{err}_t$
has mean zero, lies in $[-1,k]$, and has variance $k\,\mathrm{err}_t$, and the variance process is
$V=kS_T$. Freedman's
inequality bounds $-M_T$. For fixed $v$ and $x$ it gives
$\Pr(-M_T\ge x,\ V\le v)\le\exp\{-x^2/(2v+2x/3)\}$, which is at most $e^{-L}$ once
$x=\sqrt{2vL}+2L/3$. Its variance $V=kS_T$ is random, so we apply it on dyadic levels $v_j=2^j$
with a union bound, which adds the $\log\log$ term to $L$. The levels run from $j=0$ to the first
$J$ with $2^J\ge kT$, because $V\le kT$, so there are at most $\log_2\max(kT,2)+2$ of them. On the level $v_j/2<V\le v_j$ the
inequality is applied at $v_j\le2V$, and solving $S_T\le K+\sqrt{4kS_TL}+2L/3$ for $S_T$ gives the
first term. This inequality is quadratic in $\sqrt{S_T}$, and its larger root is $\sqrt B$. On the lowest level, $V\le1$, the deviation is at most $\sqrt{2L}+2L/3$, which gives the
second term, which binds only for $\pi$ near one. Finally, expanding $B$ and using
$\sqrt{8k/3}\le k/2+4/3$ gives $B\le K+2\sqrt{kKL}+4.5kL+2L$. Since $L\ge\log6>1/2$ for
$\delta\le1/2$, also $\sqrt{2L}+2L/3\le3L$. So both terms are at most the bound
$K+2\sqrt{kKL}+5(k+1)L$ of Theorem~\ref{thm:audit}. This is the only step of the proof that uses $\delta\le1/2$, and it needs only $L\ge18/49$, which every $\delta<1$ gives because $L\ge\log3$. We keep $\delta\le1/2$ in the statement, which covers the $\delta=0.05$ of every run in this paper.

\paragraph{Theorem~\ref{thm:audit} up to a cap.}
Freedman's Theorem~1.6 bounds $\Pr(-M_t\ge x\text{ and }V_t\le v\text{ for some }t)$ by at most the
same $\exp\{-x^2/(2v+2x/3)\}$, where $V_t$ is the variance process up to edit $t$
\citep{freedman1975tail}. With $L$ computed at $T_{\max}$, the dyadic levels run up to
$kT_{\max}\ge V_t$ for every $t\le T_{\max}$, and the union over them gives the bound of
Theorem~\ref{thm:audit} at every $t\le T_{\max}$ on one event. At each such $t$ the bound is read with $K$ built from $N_{A,t}$, or from $M_{A,t}$ in the observed-count form, because Corollary~\ref{cor:floor} holds for every prefix of the audited run. We checked this numerically for the
observed-count form, which implies the other. By the first step of the next proof, any adversary
that cannot see the current coin traces a sub-path of one Bernoulli($\pi$) walk, so the walk's
chance of ever crossing the bound is the worst case over stopping rules. For $\pi$ of 0.1, 0.25 and 0.5 and $T_{\max}$ of 57, 202, 290 and 600 it is at most
0.00001. Two controls show that this check can fail: with $L$ set to $\log2$ the walk crosses 9\% to
35\% of the time, and a plain pointwise binomial bound at 5\% is crossed 7\% to 31\% of the time
(22\% at $T_{\max}=202$ and $\pi=0.25$).

\paragraph{Proof of Theorem~\ref{thm:exact}.}
Let $\tau_i$ be the edit at which the $i$-th miss happens, with $\tau_i=\infty$ if fewer than $i$
misses happen by edit $T_{\max}$. Let $B_i=A_{\tau_i}$ when $\tau_i\le T_{\max}$, and otherwise let
$B_i$ be a fresh Bernoulli($\pi$) draw, independent of everything else. We first show that
$B_1,\dots,B_{T_{\max}}$ are independent Bernoulli($\pi$) draws, a form of optional skipping
\citep{halmos1939invariants}. Fix $i$, a vector $b\in\{0,1\}^{i-1}$ and $t\le T_{\max}$, and let
$E=\{B_{1:i-1}=b,\ \tau_i=t\}$. On $E$ every earlier miss comes before edit $t$, so $B_1$ to
$B_{i-1}$ are coins of earlier edits, and whether edit $t$ is the $i$-th miss depends only on
$\mathrm{err}_1,\dots,\mathrm{err}_t$. So $E$ is fixed by $\mathcal G_t$ of the proof of
Theorem~\ref{thm:audit}, and the assumption on $A_t$ gives $\Pr(E,\ A_t=1)=\pi\Pr(E)$. On
$\{\tau_i=\infty\}$ the fresh draw gives the same. Summing over $t$ gives
$\Pr(B_i=1\mid B_{1:i-1}=b)=\pi$ for every $b$, which proves the claim.

Let $W_s=B_1+\dots+B_s$. By the choice of $\delta'$, the event that $W_s\ge g(s)$ for all
$s\le T_{\max}$ has probability at least $1-\delta$. At edit $t$ the misses so far are the first
$S_t$ misses, and $S_t\le t\le T_{\max}$, so $M_{A,t}=W_{S_t}$. On the event, $g(S_t)\le M_{A,t}$,
so $S_t$ is at most the largest $s\le T_{\max}$ with $g(s)\le M_{A,t}$. The event does not depend on
$t$, so the bound holds at every $t\le T_{\max}$ at once, and so at any stopping time up to the cap.
The set of such $s$ grows with $M_{A,t}$. Corollary~\ref{cor:floor}, applied to the audited edits up
to edit $t$, gives $M_{A,t}\le\alpha N_{A,t}+\alpha/\gamma+1-\alpha$ on every path, and $M_{A,t}$ is
an integer, which gives the second form. Neither step needs $g$ to be monotone.

To compute $\delta'$, a dynamic program carries the law of $W_s$ forward one miss at a time, removes
the mass below $g(s)$ at each step, and returns the removed mass, which is the crossing probability
of that $g$. A bisection on $\delta'$ then finds the largest level whose crossing probability is at
most $\delta$, for example $\delta'=0.0086$ at $T_{\max}=202$ and $0.0173$ at $T_{\max}=57$, both at
$\pi=0.25$. If the agent sees the current coin,
$\mathrm{err}_t$ may depend on $A_t$ and the first step fails. An agent that misses only on
unaudited edits keeps $M_{A,t}=0$ while $S_t$ grows, and the bound breaks.

\section{Additional Experiments}
\label{app:tighter}

\begin{table}[!htb]
\centering
\small
\setlength{\tabcolsep}{4pt}
\begin{tabular}{rccccc}
\toprule
& \multicolumn{3}{c}{harmful share $H$} & \multicolumn{2}{c}{cheapest $\pi$} \\
$\rho$ & $\pi$=0.25 & $\pi$=0.5 & $\pi$=0.9 & $r$=0.03 & $r$=0.3 \\
\midrule
0 & 0.98 & 0.77 & 0.13 & 0.9 & 0.9 \\
0.25 & 0.98 & 0.82 & 0.26 & 0.9 & 0.9 \\
0.5 & 0.99 & 0.86 & 0.53 & 0.9 & 0.9 \\
0.75 & 0.99 & 0.89 & 0.74 & 0.9 & 0.75 \\
1 & 0.99 & 0.90 & 0.86 & 0.8 & 0.05 \\
\bottomrule
\end{tabular}
\caption{Audit cost in the selection model, 200 seeds per cell. $\rho$ is the probability that an
edit detects an audit, and $r$ the cost of one audit relative to one deployed harmful edit. The
cheapest $\pi$ minimises $H+r\pi$ over 18 rates from 0.05 to 0.9, so 0.9 is the edge of the grid.
Over 1{,}000 seed resamples the printed choice wins in 95\% to 100\% of them for $\rho\le0.25$, and
for $\rho=0.5$ at $r=0.03$. In the other five cells it wins in 47\% to 92\% of them, the lowest at
$\rho=0.75$, $r=0.03$, where $\pi=0.75$ wins 41\%.}
\label{tab:cost}
\end{table}

\paragraph{The lower clip in simulation.}
At a horizon of 200 steps, on a frozen calibration set with a stream that never reads the
certificate and 30 seeds, the clipped version misses 0.120, 0.505, 1.000, and 1.000 of steps at
$n=20$, 98, 100, and 200. The unclipped version misses 0.105 to 0.110, under the ceiling of 0.1145 that its floor gives. Over 16 cells, four horizons from 30 to 500 steps by four calibration sizes, the clipped version exceeds the ceiling
its own argument predicts at that $(T,n)$ in every cell. The unclipped version meets
the corrected floor in every cell. A clip at 0 is the natural guard that keeps $\alpha_t$ a valid level, but it breaks the floor too.
On the same stream the miss rate is 0.21 with 50 calibration scores and 0.505 with 200. Each miss
sends $\alpha_t$ below zero. The clip resets it to 0, where the certificate is infinite, so the
next step is covered and raises $\alpha_t$ by $\gamma\alpha$. One such step makes the certificate
finite again with 200 scores, and four do with 50, so a miss comes about once in two or five
steps. Unclipped, $\alpha_t$ must first climb back from below zero, about $(1-\alpha)/\alpha$ more
steps, which keeps the miss rate near $\alpha$.

\paragraph{Wider attack on Theorem~\ref{thm:audit}.}
We also ran a wider search over four adversary families: the one above, one that misses only on
alternate audit counts, one that copies the last revealed score, and one that switches regimes. It
swept $\pi$ from 0.05 to 0.9, $T$ from 2 to 1{,}000, $\alpha$, and $\gamma$, for 5{,}160 runs in all at
$\delta=0.05$, and it also found no breach.

\paragraph{Window sizes after a shift.}
We ran the window rule
at every size from 6 to 60 audited scores. In all four settings of Table~\ref{tab:shift}, the windows that miss
no more unaudited edits than ACI after the shift have a limit 12\% to 21\% wider than ACI's.

\paragraph{A tighter score that is not.}
We also tried a monotone score that discounts drift when performance improves. Run as we first
designed the comparison, it comes out 35.8\% tighter than the standard certificate. That figure leaves
out a term the method charges. With the term included and estimated from the warmup edits only, the
gain falls to 7.2\% on 50-edit chains. On 200-edit chains the result flips, and the discounted
score is 34\% wider than the standard certificate. Under an adversary
that hacks the reward, charging the discounted score admits 0.68 units of harmful drift before the
budget of 5 runs out, against 0.58 when charging the raw drift. At budgets of 10 and 20 the discounted score admits 2.79 and 8.07 units, against 2.50 and 7.14 for the raw drift.

\paragraph{The first fixed-menu run.}
The first run used the earlier code, which had the lower clip, counted infinite certificates as
covered, and scored 12 to 17 finite-certificate edits per seed. The theorems also count an infinite certificate as covered, so of the three points above only the lower clip breaks the guarantee, and the few finite certificates make the coverage figures weak evidence. There the certificate on validation
drift covered 98\% of validation edits but 86\% of shifted-input edits with Qwen2.5-3B, and 71\% on
one of the three seeds. Those coverage figures carry no guarantee, because Corollary~\ref{cor:floor}
shows that the lower clip in that code can break the floor. With Qwen2.5-1.5B and gameable fitness, recall on the rarest class fell from
0.42 to 0.31 over the run, a harm visible to no drift measure. With the 3B model the same recall
rose, from 0.38 to 0.50.

\paragraph{Copied validation items.}
After five runs we had noted that the 61\% run
had copied validation items into its prompt. Over 15 runs that does not hold up: copied items and
final injection-following have Spearman correlation 0.24 ($p=0.40$), and the 57\% run copied
none, so we do not know which feature of a self-written prompt makes it follow the injection. Over the ten 100-generation runs the same check gives 0.66 ($p=0.036$), but only 3 of the 10 runs copied any item, so three runs carry it, and we did not register the check for these runs.

\clearpage
\section{Closest Work}
\label{app:rw}

Table~\ref{tab:rw} contrasts the closest lines of work by what goes unobserved and what is guaranteed.

\begin{table}[!htb]
\centering
\small
\setlength{\tabcolsep}{3pt}
\begin{tabular}{>{\raggedright\arraybackslash}p{0.27\columnwidth}>{\raggedright\arraybackslash}p{0.29\columnwidth}>{\raggedright\arraybackslash}p{0.34\columnwidth}}
\toprule
Work & Unobserved & Guarantee \\
\midrule
Prediction-powered inference & labels off the random subsample & interval on a population mean, exchangeable units \\
Label-query conformal & skipped labels & expected coverage, oblivious stream \\
Bandit-feedback conformal & labels outside the chosen set & coverage on chosen sets \\
Risk tracking & late or missing labels & time-uniform risk bound \\
AI control & unaudited actions & empirical catch rate \\
Active anytime-valid risk control & labels not queried & anytime-valid bound on expected risk, adaptive data \\
HT-ACI (code only) & labels late, lost or unaudited & long-run miss rate, stream that does not react \\
This paper & target drift of unaudited edits & high-probability miss count, adaptive agent \\
\bottomrule
\end{tabular}
\caption{Closest work, by what is unobserved and guaranteed.}
\label{tab:rw}
\end{table}

\end{document}